\documentclass[10pt,twocolumn,letterpaper]{article}
\usepackage[pagenumbers]{cvpr}
\DeclareRobustCommand{\estimator}{\textit{PercepT}}
\AddToHook{package/hyperref/after}{\pdfstringdefDisableCommands{\def\estimator{PercepT}}}
\usepackage{multirow}
\usepackage{array}
\usepackage{microtype}
\definecolor{authormergered}{RGB}{175,24,34}

\usepackage{placeins}
\newif\ifmethodsmerged
\methodsmergedfalse

\makeatletter
\newcommand{\capturemeanband}[1]{\noalign{\vbox to 0pt{\color[HTML]{#1}\hrule height\dimexpr\ht\@arstrutbox+\dp\@arstrutbox\relax width\linewidth\vss}}}
\makeatother

\usepackage{enumitem,etoolbox}
\newcommand{\viewFE}{\ensuremath{\mathrm{Failed\mbox{-}Exist}}}
\newcommand{\viewSucc}{\ensuremath{\mathrm{Succeed}}}
\newcommand{\viewAll}{\ensuremath{\mathrm{All}}}
\newcommand{\dataset}{\textit{ImageNet-ES Diverse}}

\definecolor{revisionblue}{RGB}{18,64,175}
\DeclareRobustCommand{\paperrevision}[1]{#1}
\definecolor{cvprblue}{rgb}{0.21,0.49,0.74}
\usepackage[pagebackref,breaklinks,colorlinks,allcolors=cvprblue]{hyperref}
\title{\estimator{}: Perceptual Uncertainty for Model-Specific Image Quality Estimation under Physical Capture Shifts}
\author{Eunsu Baek\qquad Keondo Park\qquad Jiyoon Kim\\
Sojung Kim\qquad Taesik Gong\qquad Hyung-Sin Kim}


\DeclareRobustCommand{\archchange}[1]{#1}
\DeclareRobustCommand{\riskedit}[1]{#1}
\DeclareRobustCommand{\conceptedit}[1]{#1}
\DeclareRobustCommand{\captionedit}[1]{#1}
\DeclareRobustCommand{\scopeedit}[1]{#1}
\providecommand{\LayerAllEarlyAcc}{72.29}
\providecommand{\LayerAllFullAcc}{72.20}

\providecommand{\LayerAllScoreFortyAUROC}{91.97}

\providecommand{\LayerAllATSScoreFortyAUROC}{83.44}

\providecommand{\LayerFETSFullAUROC}{73.57}

\providecommand{\LayerAllMSPAUROC}{91.50}
\providecommand{\LayerEarlyLatencySavingLow}{49.24}
\providecommand{\LayerEarlyLatencySavingHigh}{82.68}

\begin{document}
\maketitle
\newcommand{\MainModelCount}{13}
\newcommand{\InKFigureBalancedGap}{2.56}
\newcommand{\InKFigureFEGap}{3.96}
\newcommand{\InKFigureShare}{15.6}
\newcommand{\TinyHeadFigureBalancedGap}{1.47}
\newcommand{\TinyHeadFigureFEGap}{1.39}
\newcommand{\TinyHeadFigureShare}{17.9}
\newcommand{\InKFigureAccSucceed}{96.6}
\newcommand{\InKFigureAccFE}{37.8}
\newcommand{\InKFigureLeadFrom}{9}
\newcommand{\MainAcc}{65.95}
\newcommand{\MainDeltaAcc}{2.23}
\newcommand{\MainAUROC}{85.21}
\newcommand{\MainDeltaAUROC}{1.15}
\newcommand{\MainAUPR}{67.48}
\newcommand{\MainDeltaAUPR}{1.81}
\newcommand{\MainAURC}{49.13}
\newcommand{\MainDeltaAURC}{0.74}
\newcommand{\TinyAcc}{63.15}
\newcommand{\TinyDeltaAcc}{1.47}
\newcommand{\TinyAUROC}{84.73}
\newcommand{\TinyDeltaAUROC}{0.78}
\newcommand{\TinyAUPR}{65.01}
\newcommand{\TinyDeltaAUPR}{1.23}
\newcommand{\TinyAURC}{51.85}
\newcommand{\TinyDeltaAURC}{0.51}
\newcommand{\MainSucceedPct}{71.12}
\newcommand{\MainFEPct}{13.83}
\newcommand{\MainFDPct}{15.05}
\newcommand{\MainAllFEPercent}{16.28}
\newcommand{\MainAllAcc}{73.45}
\newcommand{\MainAllAccATS}{72.21}
\newcommand{\MainAllAccMSP}{71.12}
\newcommand{\MainAllGapMSP}{2.33}
\newcommand{\MainAllGapATS}{1.24}
\newcommand{\MainSucceedAcc}{96.22}
\newcommand{\MainSucceedAccATS}{94.94}
\newcommand{\SucceedGainAUROC}{0.39}
\newcommand{\SucceedDropAUPR}{0.44}
\newcommand{\BalancedGainOverMSP}{15.95}
\newcommand{\DinoBaseAUROCGap}{3.19}
\newcommand{\BalancedAccWins}{12}
\newcommand{\SucceedRoundedAURC}{24.8}

\newcommand{\PairedFEOurs}{35.68}
\newcommand{\PairedFEATS}{32.51}
\newcommand{\PairedFEDelta}{3.17}
\newcommand{\PairedFELow}{1.90}
\newcommand{\PairedFEHigh}{4.47}
\newcommand{\PairedFEAUROCLow}{0.80}
\newcommand{\PairedFEAUROCHigh}{1.69}
\newcommand{\PairedFEAUPRLow}{1.57}
\newcommand{\PairedFEAUPRHigh}{2.78}
\newcommand{\PairedFEAURCLow}{-1.15}
\newcommand{\PairedFEAURCHigh}{-0.61}
\newcommand{\PairedBalancedOurs}{65.95}
\newcommand{\PairedBalancedATS}{63.72}
\newcommand{\PairedBalancedDelta}{2.23}
\newcommand{\PairedBalancedLow}{1.57}
\newcommand{\PairedBalancedHigh}{2.88}
\newcommand{\PairedBalancedAUROCLow}{0.92}
\newcommand{\PairedBalancedAUROCHigh}{1.39}
\newcommand{\PairedBalancedAUPRLow}{1.50}
\newcommand{\PairedBalancedAUPRHigh}{2.14}
\newcommand{\PairedBalancedAURCLow}{-0.89}
\newcommand{\PairedBalancedAURCHigh}{-0.60}

\begin{abstract}
\scopeedit{People can often tell at a glance that a view is unclear before identifying its contents. Under changes in lighting or camera settings, a vision model can instead remain confident about a familiar subject it misclassifies. We find that strong local activations can coexist with broad regions of weak spatial detail, a distinction that pooling can obscure. We introduce \estimator{}, a model-specific image quality estimator that measures feature-level perceptual uncertainty through spatial flatness relative to low-pass reconstructions. Its quality score estimates whether a frozen classifier will recognize an image correctly, enabling comparison of different captures of the same scene. Across \MainModelCount{} classifiers on two physical capture benchmarks, ImageNet-ES Luminous and Diverse, \estimator{} recovers \PairedFEOurs\% of recoverable maximum softmax probability (MSP) failures while preserving \MainSucceedAcc\% of MSP successes. Weighting these groups equally, it ranks first or tied first on selection accuracy, AUROC, AUPR, and AURC for every classifier at the reported precision. Scoring with the first 10\% of blocks alone yields \LayerAllEarlyAcc\% selection accuracy on the observed scene mix, versus \MainAllAccMSP\% for full-forward MSP, supporting early assessment of model-specific image quality.}
\end{abstract}

\section{Introduction}
\label{sec:intro}

\scopeedit{At an eye exam, we may squint at a blurred letter before we can name it. Recognizing that a view is unclear does not require knowing what it shows. Can a model make a similar distinction before its final prediction? A change in illumination or camera settings can make a frozen classifier misidentify a subject it recognized a moment earlier~\cite{es,adaptivecamera}. We define model-specific image quality by whether the classifier can recognize the subject correctly, and evaluate it by ranking captures of the same scene under different sensor settings. An adaptive camera can use such an estimate to select a view or try another exposure. A monitoring or driving system can use the same ranking to defer predictions it cannot trust~\cite{geifman2017selective}. Both decisions require a measure of image quality tied to the target model.}

\begin{figure}[!t]
    \centering
    \includegraphics[width=\columnwidth]{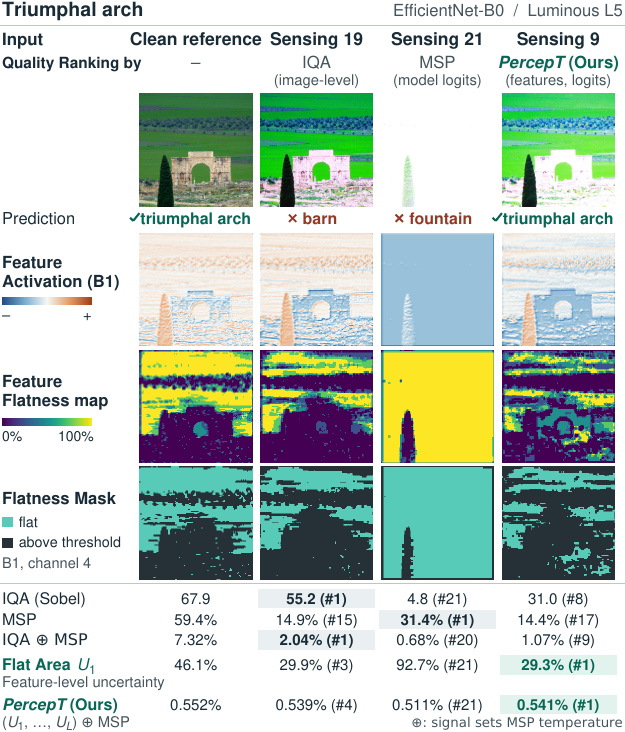}
    \caption[Best Image Selection for Robust Classification]{\captionedit{\textbf{Best Image Selection for Robust Classification under Sensor and Environment Shifts (Adaptive Sensing Scenario).}
    Image-level IQA and logit-based MSP each select an error. \estimator{} uses feature flatness to rank a correct capture first (17th by MSP). On recoverable MSP failures, \estimator{} achieves the highest mean within-scene AUROC (\LayerFETSFullAUROC\%) among the classifier-based methods we evaluate, averaged over \MainModelCount{} classifiers on two physical capture benchmarks (\textit{ImageNet-ES Luminous} and \dataset{}). Flatness from the first 10\% of blocks alone reaches 72.23\% without computing the final logits.}}
    \label{fig:intro-arch}
    \vspace{-4pt}%
\end{figure}
\begin{figure*}[t]
    \centering
    \begin{minipage}[b]{0.68\linewidth}
        \includegraphics[width=\linewidth]{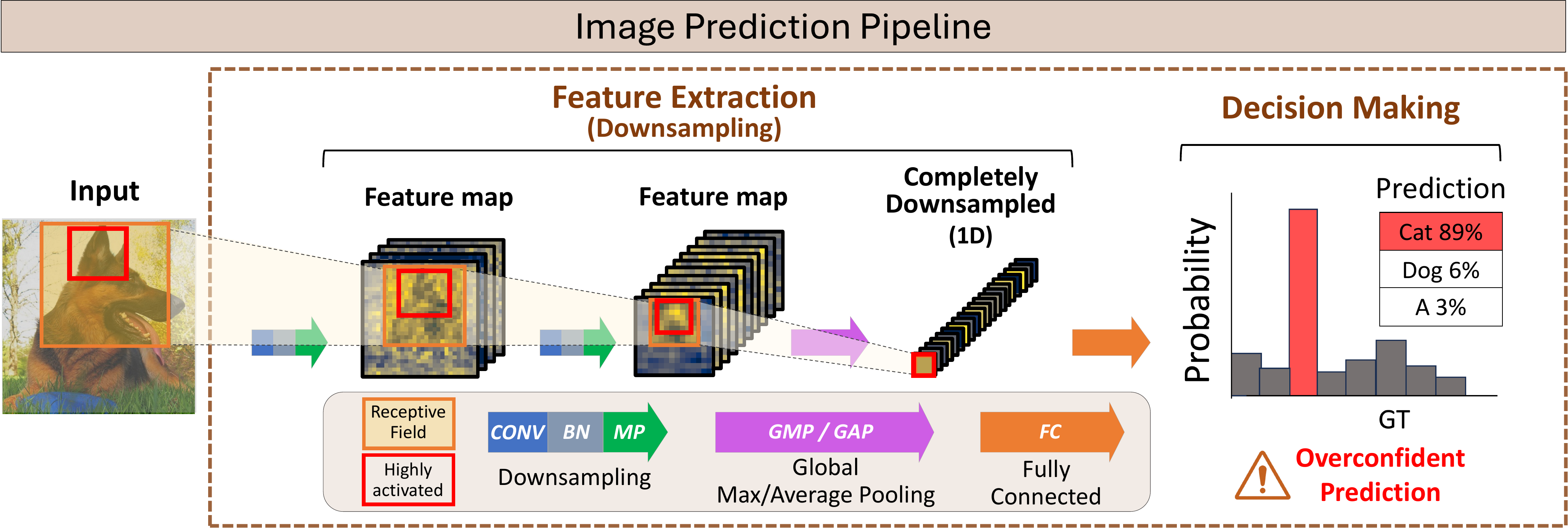}
        \par\vspace{2mm}
        \includegraphics[width=\linewidth]{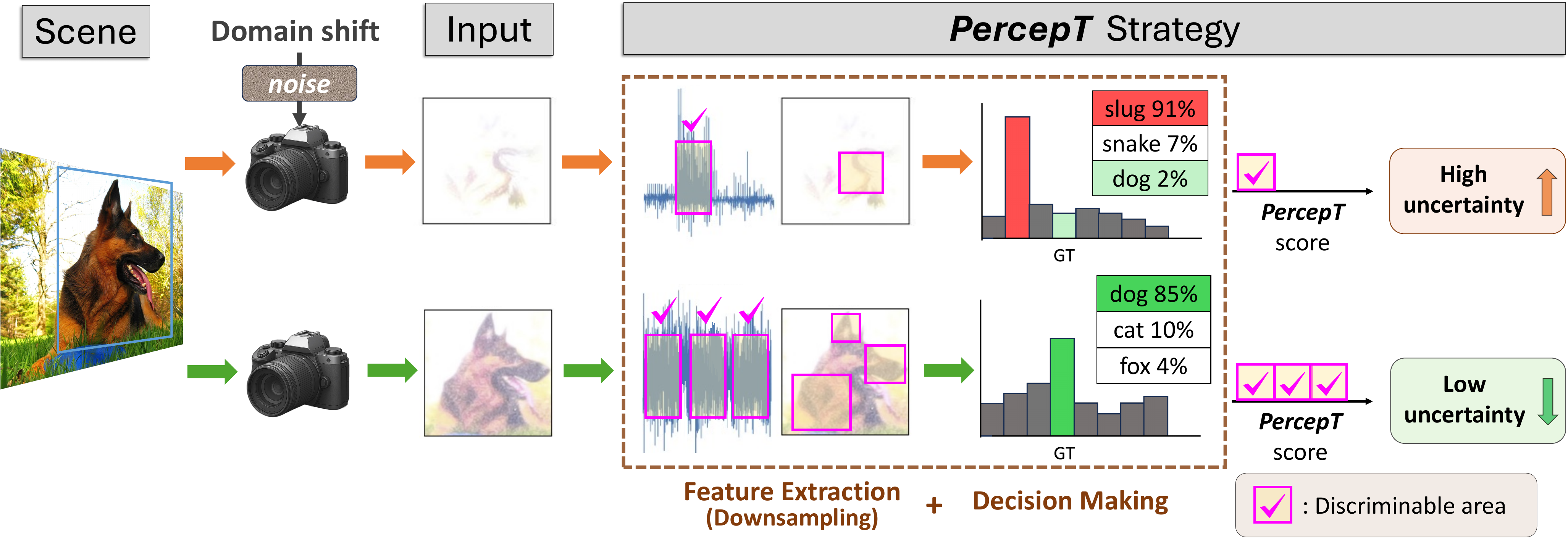}
    \end{minipage}%
    \hfill
    \begin{minipage}[b]{0.30\linewidth}
        \includegraphics[width=\linewidth]{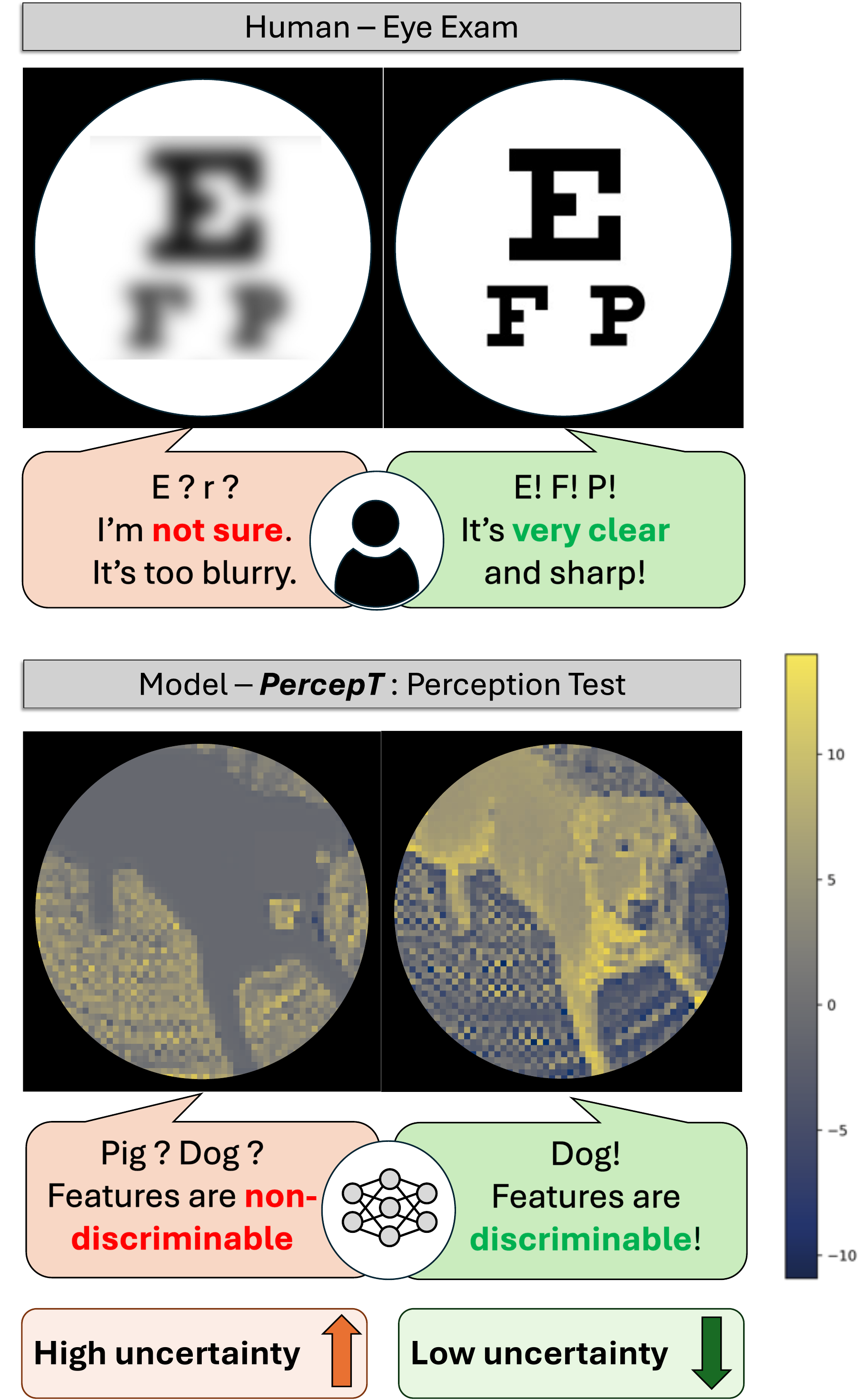}
    \end{minipage}

    \caption{\archchange{\textbf{How perceptual uncertainty informs model-specific quality estimation as camera sensor settings and environmental conditions change.}}
    (a) Downsampling can obscure how broadly a channel responds.
    (b) For two captures of the same subject, \estimator{} uses \conceptedit{the area with weak spatial detail} and the classifier logits to score how reliably the classifier can recognize the subject.
    (c) The perception-test analogy concerns the model's ability to use an input.}
    \label{fig:strategy}\label{fig:concept}\label{fig:whyoverconfidence}
\end{figure*}

\scopeedit{Image sharpness and prediction confidence offer different, incomplete answers. Noise can increase an edge score even as it impairs recognition; in Fig.~\ref{fig:intro-arch}, both Sobel and maximum softmax probability (MSP) favor incorrect captures of the arch. Many out-of-distribution (OOD) scores were developed to detect inputs from unfamiliar classes~\cite{msp,energy,knn}. Here, a familiar class can become hard to recognize under a capture shift. Scores computed from final logits require full inference and can still rank a confident error first.}

\scopeedit{We examine what is lost between a spatial feature map and the final prediction. In the confident error in Fig.~\ref{fig:preliminary}, a few locations still respond strongly while much of the channel varies little. Spatial aggregation can obscure where those responses occurred and how much of the map carries detail (Fig.~\ref{fig:strategy}a). Two maps can likewise have the same mean rectified activation, as used by ATS~\cite{ats}, despite markedly different spatial patterns. This observation motivates measuring how much of the map retains little spatial detail before aggregation.}

\scopeedit{We introduce \estimator{} (Perception Test for Neural Networks), which measures feature-level perceptual uncertainty through spatial flatness relative to low-pass reconstructions. Counting flat locations keeps their spatial extent visible even when strong responses remain elsewhere. This signal yields a quality score for comparing correctly and incorrectly recognized captures of the same scene. It is available at intermediate blocks and can be combined with the final logits when full inference is used. Our contributions are:}
\begin{itemize}[leftmargin=*,topsep=2pt,itemsep=1pt,parsep=0pt]
\item \scopeedit{\textbf{Feature-level perceptual uncertainty score.} We study how pooling changes within-scene risk ranking and compare block-level proxies across depth. These analyses motivate flat area as an interpretable measure of perceptual uncertainty.}
\item \scopeedit{\textbf{Selection and ranking.} Across \MainModelCount{} frozen classifiers, \estimator{} ranks first or tied first on all four Balanced metrics for every classifier at the reported precision. It recovers \PairedFEOurs\% of recoverable MSP failures and retains \MainSucceedAcc\% of MSP successes. On DINOv2-g, full scoring adds 4.3--6.8\% latency and 0.41~MiB peak GPU memory over MSP.}
\item \scopeedit{\textbf{Early screening.} On the observed scene mix, scoring with the first 10\% of blocks selects a correct capture in \LayerAllEarlyAcc\% of scenes, versus \MainAllAccMSP\% for full-forward MSP. At batch size 32, scoring latency falls by \LayerEarlyLatencySavingHigh\% relative to MSP; peak GPU memory rises by 1.24\%.}
\item \scopeedit{\textbf{Capture data.} We document a \dataset{} validation split of 414{,}000 physical captures for studying changes in recognition under controlled sensor and lighting shifts (Appendix~G).}
\end{itemize}

\section{Related Work}

\label{sec:related}

\textbf{Practical gap in existing risk and quality estimation.}
Selective prediction, calibration, uncertainty estimation, and out-of-distribution (OOD) detection have been widely studied as approaches to estimating prediction reliability at test time~\cite{msp,geifman2017selective,corbiere2019addressing,guo2017calibration,nado2021uncertainty}.
\riskedit{For a camera adjusting its exposure between frames~\cite{adaptivecamera,wong2024madeye}, or a driving system deciding whether to rely on its current view, it matters \emph{when} a risk score becomes available. MSP and energy need the final logits~\cite{msp,energy}; scores computed from pooled final features, such as deep $k$NN and ViM~\cite{knn,vim}, also require the full backbone. Even a frame that will be discarded incurs this cost.}
\riskedit{Pixel entropy and image quality assessment (IQA) scores are available before inference, but do not observe what the classifier recognizes. For example, noise can introduce strong edges: with the scoring direction fixed, Sobel magnitude ranks correct captures above or below chance depending on the corruption (Appendix~E.1). We ask whether the classifier's own intermediate features can give earlier evidence of recognition failure.}

\medskip
\textbf{Methodological gap in overconfidence handling.}
\scopeedit{ReAct clips unusually high penultimate activations before scoring the resulting logits~\cite{react}. ATS uses mean rectified activations from intermediate layers to set a temperature for the final logits~\cite{ats}. Neither statistic explicitly measures how much of a feature map has lost spatial detail. A few large activations can yield the same mean as many moderate ones. On our capture validation data, the discriminative power of the raw ATS statistic varies with depth and backbone (Appendix~E.2). \estimator{} uses feature flatness to estimate whether an image will be recognized correctly, with an early block score or a score that also uses the final logits.}

\section{\conceptedit{Preliminary Analysis: Perceptual Uncertainty Before Spatial Aggregation}}
\label{sec:preliminary}

\begin{figure*}[t]
    \centering
    \begin{subfigure}{0.081\textwidth}
        \centering
        \includegraphics[width=\textwidth]{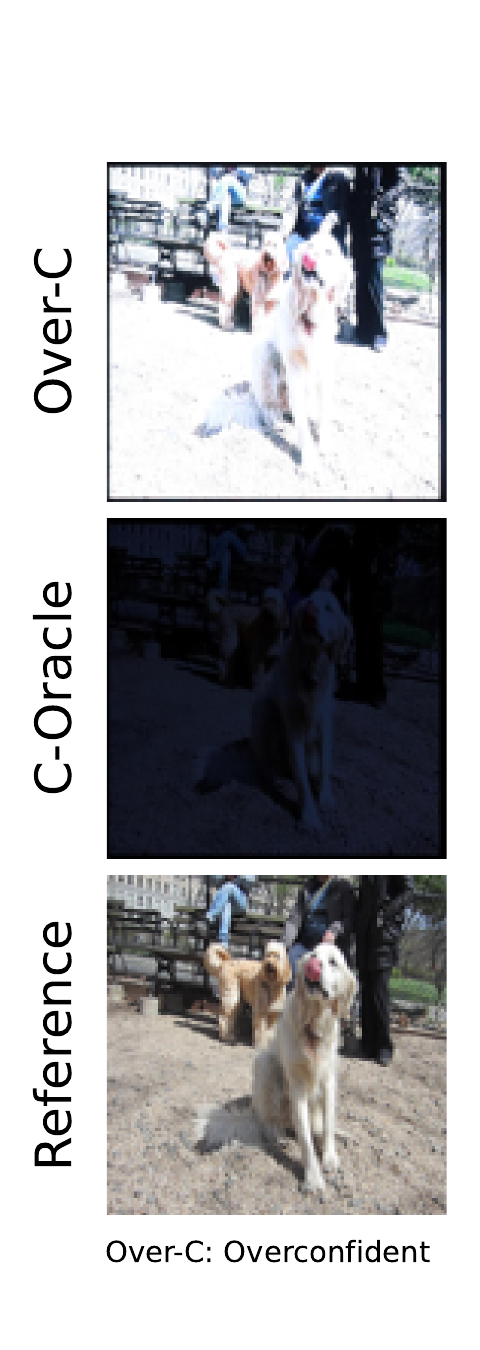}
        \caption{Original}
        \label{fig:preliminary_orig}
    \end{subfigure} 
    \begin{subfigure}{0.406\textwidth}
        \centering
        \includegraphics[width=\textwidth]{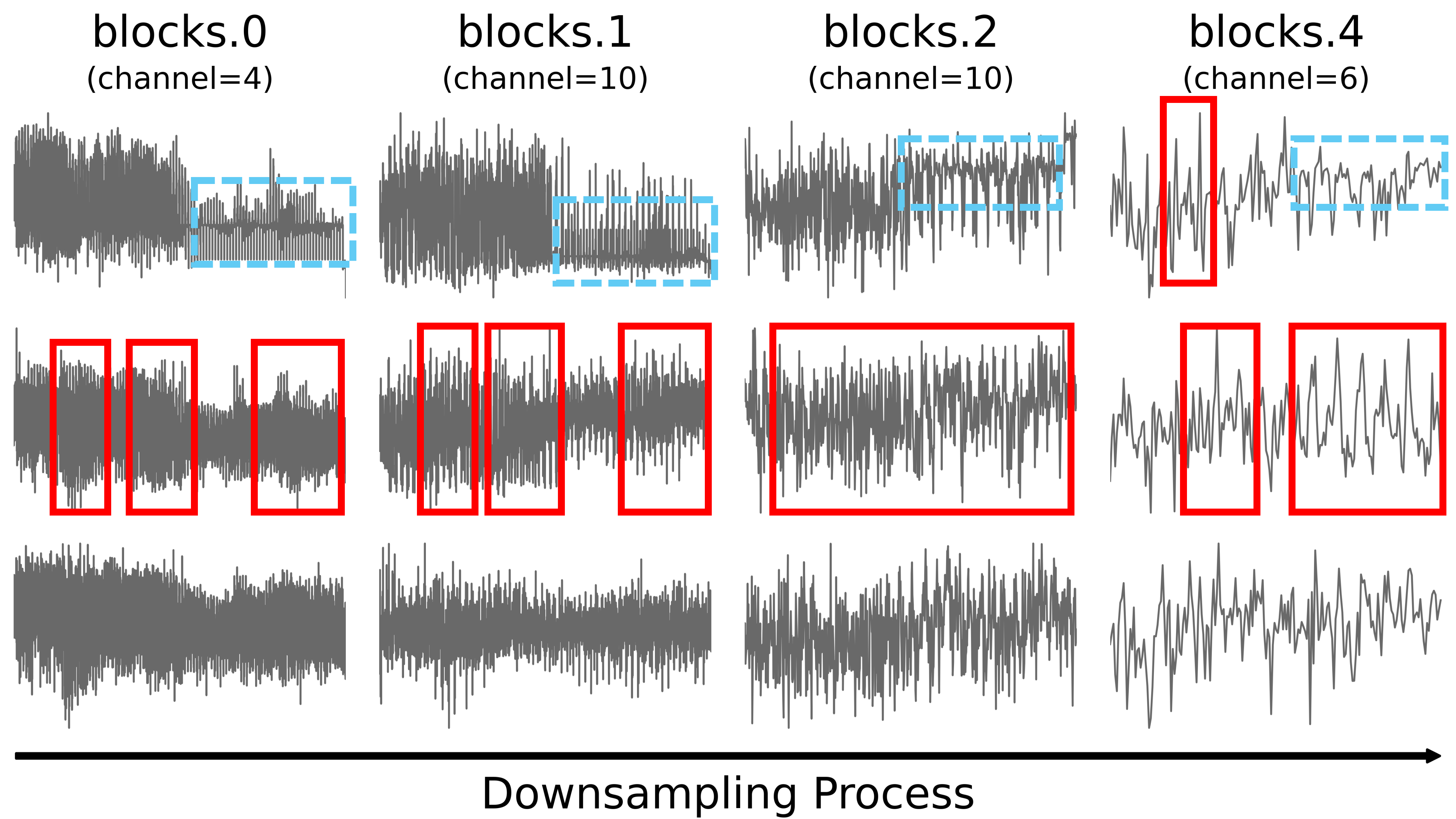}        
        
        \caption{1D-channel activation}
        \label{fig:preliminary_1dchn}
    \end{subfigure}
    \begin{subfigure}{0.264\textwidth}
        \centering
        \includegraphics[width=\textwidth]{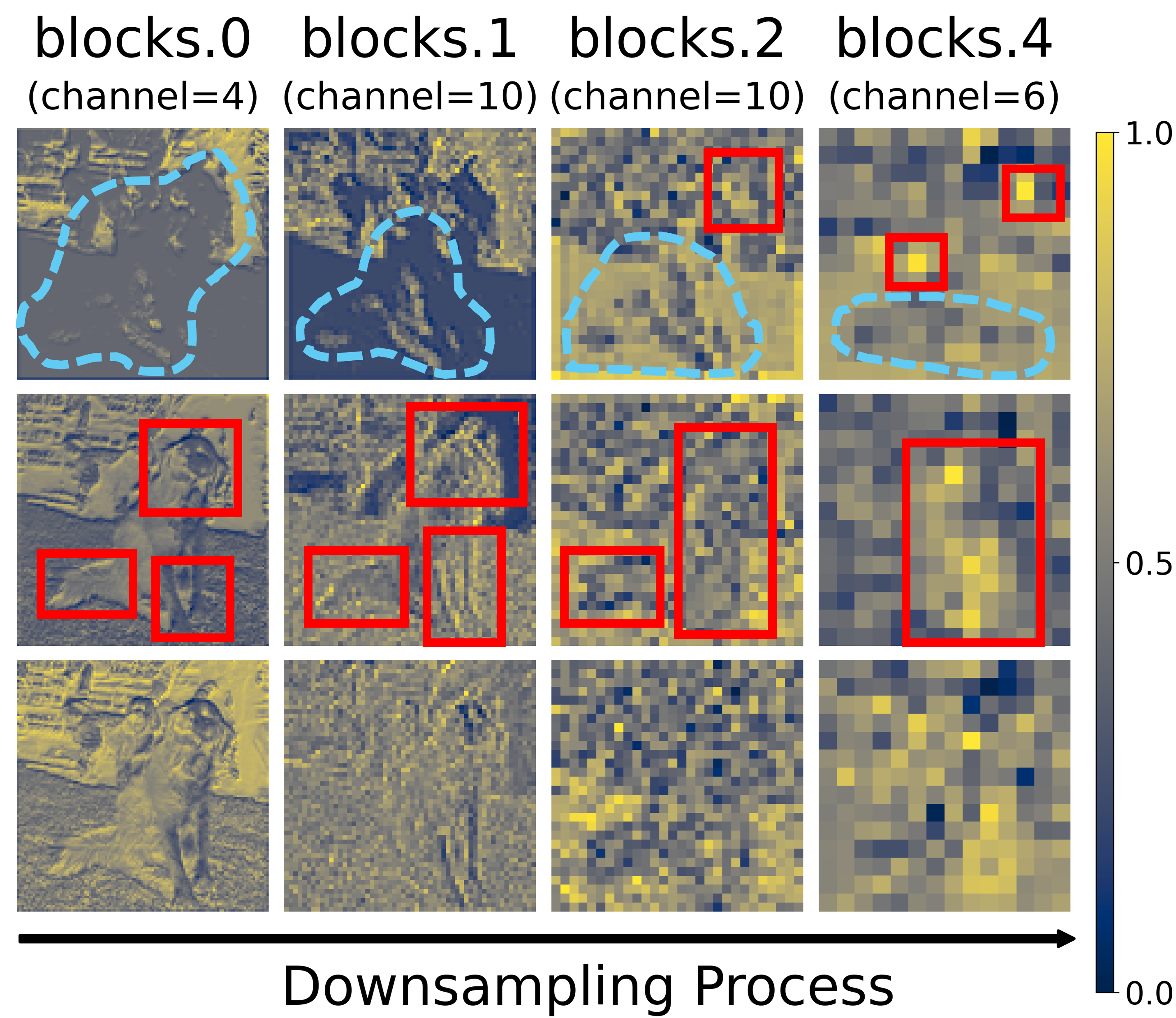}        
        
        \caption{2D-channel activation}
        \label{fig:preliminary_2dchn}
    \end{subfigure}
    \begin{subfigure}{0.229\textwidth}
        \centering
        \includegraphics[width=\textwidth]{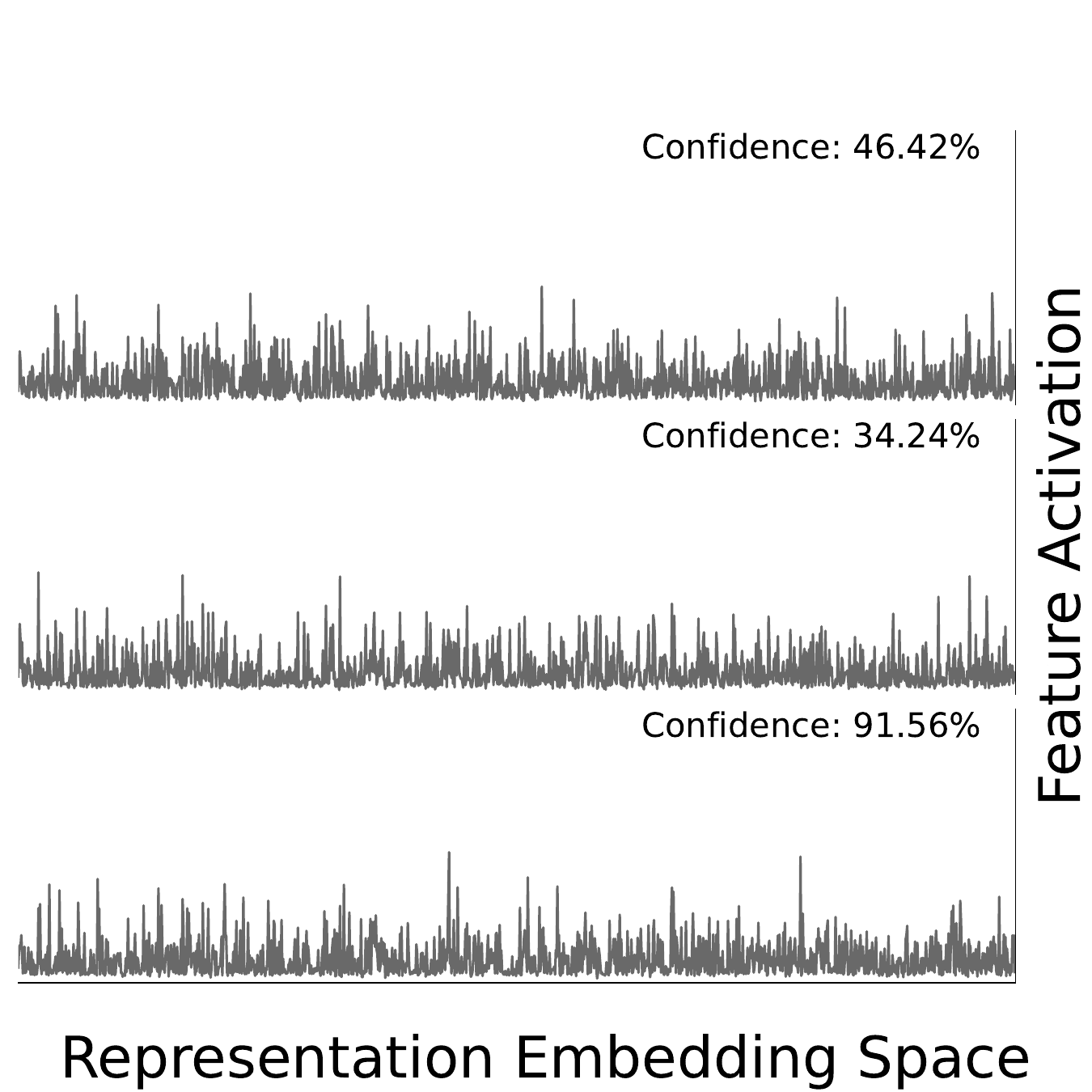}        
        
        \caption{Fully downsampled}
        \label{fig:preliminary_completely}
    \end{subfigure}
    
    \caption{
        An overconfident error before and after spatial aggregation.
        \conceptedit{Red boxes mark strong local responses, and cyan outlines mark regions with little spatial contrast.}
        After global pooling, the spatial extent of these responses is no longer visible.
        \scopeedit{See Appendix~F.3 for scene and channel selection and how the panels were drawn.}
        }
    
    \label{fig:preliminary}
\end{figure*}

\conceptedit{As receptive fields grow and feature maps are downsampled, fine spatial detail can be lost~\citep{zeiler2014visualizing,luo2016understanding}. We compare captures of the same subject to ask what spatial evidence distinguishes a correct prediction from a confident error before aggregation. We then vary the pooling operator and window to test how well the resulting confidence ranks those captures.}

\paragraph{Diagnostic setup: Scenario-wise Risk Minimization (SRM).}
We use the ImageNet-ES validation set~\cite{es} and our newly curated ImageNet-ES Diverse validation split~\cite{adaptivecamera}, which contain real capture-time covariate shifts induced by environment--sensor interactions.
In our image-classification setting, a \emph{scenario} is defined as a fixed source scene under a given environment, with sensor-controlled captures treated as candidate variants.
\paperrevision{In Scenario-wise Risk Minimization (SRM), the model selects the highest-scoring capture of each scene. Selection accuracy counts how often this capture is classified correctly. For SRM, AUROC, AUPR and AURC denote within-scene metrics throughout the text, figures and tables. We omit the SRM subscript when the context is clear and label results pooled across scenes explicitly. We compute within-scene AUROC over correct and incorrect captures of the same scene, counting ties as one half, then average over scenes that contain both outcomes. AUPR and AURC likewise use the ordering within each scene. For each source and environment, validation contains 64 manual capture settings; the published test sets use 27. We use maximum softmax probability (MSP) as the selection score for this diagnostic}~\cite{adaptivecamera}.

\paragraph{\paperrevision{Finding 1: Confident errors can retain localized responses amid flat regions.}}

We focus on \viewFE{} scenarios, where confidence-based SRM selects an incorrect variant despite the existence of at least one correctly predicted variant among the available options.
For each \viewFE{} scenario, we compare three groups:
\textit{Over-C}, the selected highest-confidence incorrect variant;
\textit{C-Oracle}, the highest-confidence oracle-correct variant;
and \textit{Reference}, the source-domain image without covariate shift.

Fig.~\ref{fig:preliminary} illustrates this difference.
\conceptedit{In the illustrated channel, neighboring activations vary less across much of the \textit{Over-C} capture than in the \textit{C-Oracle} capture.}
In the corresponding 2D map, much of the channel varies little despite a few strong responses.
After global pooling, the final vectors look similar in amplitude despite this spatial difference.

\begin{figure}[!tp]\centering\captionsetup{skip=2pt,justification=raggedright,singlelinecheck=false}
\includegraphics[width=1\linewidth]{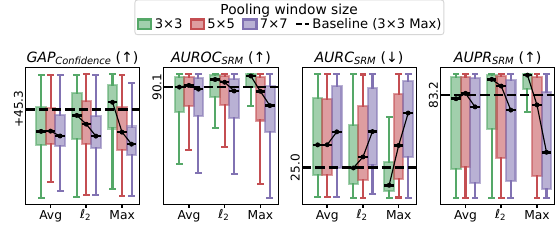}
    \caption{Pooling on ResNet-18 in mixed-correctness scenes. Each metric compares three
      operators at three window sizes. Dashed lines and labels give baseline means (\%).
      Within-scene AUPR uses trapezoidal integration.}
    \label{fig:preliminary_pool_resnet18}
\par\smallskip\captionsetup{type=figure}
\includegraphics[width=0.89\linewidth]{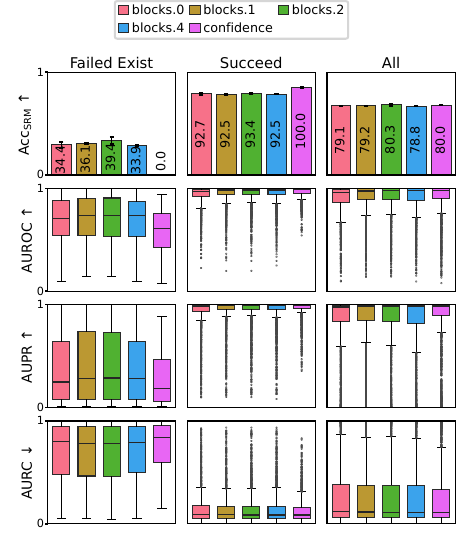}
    \caption{Single-stage selection on 2,000 Luminous validation scenes. EfficientNet-B0
      ranks 64 candidates per scene by the negative mean of its top quarter of channel flat
      areas. Labels give mean accuracy over L1 and L5. Bars and SD whiskers use a $0.85$
      display factor. Boxes show within-scene metrics. The main table combines all blocks
      to scale logits.}
    \label{fig:preliminary_boxplot_en}
\par\smallskip\captionsetup{type=figure}
\includegraphics[width=1\linewidth]{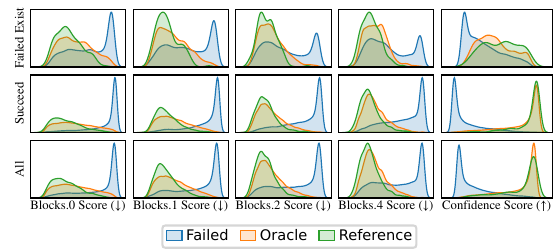}
  \caption{Flat area and confidence on the same scenes. Failed and Oracle pool all
    incorrect and correct candidates, respectively. Reference is the clean image.
    Densities share a min--max scale per panel. Lower flat area and higher confidence
    (MSP) indicate greater reliability. Figures~\ref{fig:preliminary_boxplot_en}
    and~\ref{fig:layer-wise-uncertainty-dist} omit only \texttt{blocks.3} for display.}
  \label{fig:layer-wise-uncertainty-dist}
\end{figure}

\newcommand{\prelimfinding}[1]{\par\addvspace{4pt}\noindent\textbf{#1}\nobreak\hspace{.55em}\ignorespaces}
\prelimfinding{\paperrevision{Finding 2: Stronger pooling generally worsens reliability.}}
\conceptedit{To test how sensitive confidence ranking is to spatial aggregation, we vary the pooling operator and window size in ResNet-18} (Fig.~\ref{fig:preliminary_pool_resnet18}).
We replace the default early pooling layer with average pooling, $\ell_2$ pooling, or max pooling, using 3$\times$3, 5$\times$5, and 7$\times$7 windows.
We vary pooling strength along two axes: larger pooling windows induce stronger spatial aggregation, while more selective operators impose more aggressive local summarization (AvgPool $\rightarrow$ $\ell_2$Pool $\rightarrow$ MaxPool).
\paperrevision{Within each mixed-correctness scene, we compare the highest confidence among correct captures with the highest among errors. Across pooling operators, larger windows generally reduce the confidence gap, AUROC and AUPR, while increasing AURC. This degradation is most pronounced for MaxPool, followed by $\ell_2$Pool and AvgPool. AvgPool shows a modest improvement in AUROC and AUPR from $3\times3$ to $5\times5$ before declining at $7\times7$, consistent with its less selective aggregation.}
\paperrevision{These changes in confidence ranking show that reliability under the measured shifts depends on the pooling operation in ResNet-18.}

\prelimfinding{Implication.}
\paperrevision{\conceptedit{A pooled activation does not reveal whether its response was widespread or confined to a few locations. We therefore measure spatial detail before aggregation and test whether its extent helps rank captures by correctness.}}

\newcommand{\ProxyFEAreaEarly}{0.739}
\newcommand{\ProxyFEAreaLate}{0.745}
\newcommand{\ProxyFEAreaLo}{0.739}
\newcommand{\ProxyFEAreaHi}{0.758}
\newcommand{\ProxyFEActivationEarly}{0.576}
\newcommand{\ProxyFEMsp}{0.642}
\newcommand{\ProxyAllMSP}{0.908}
\newcommand{\ProxySucceedMSP}{0.963}
\newcommand{\ProxyFEMedianLo}{0.742}
\newcommand{\ProxyFEMedianHi}{0.756}

\newcommand{\ProxyExtraScope}{Legend prefixes give the number of backbones (8 or 5).}

\begin{figure}[t]
    \centering
    \captionsetup{skip=3pt}
    \includegraphics[width=\columnwidth]{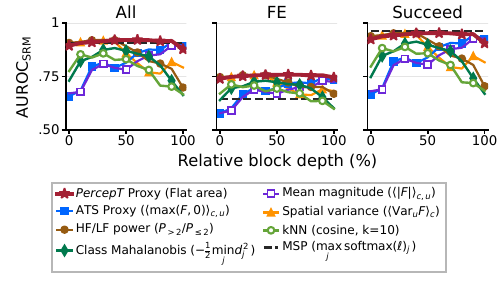}
    \caption[Block-level validation AUROC]{\paperrevision{\textbf{Block-level validation AUROC.} Each curve averages eight backbones with equal weight for Luminous and Diverse. Each block ranks the 64 candidates within scenes containing both correct and incorrect predictions. MSP uses the final logits. Flat area, ATS activation, mean magnitude and spatial variance each average over all channels with equal weights, without tuning those weights.}}
    \label{fig:raw-validation-proxies}
\end{figure}

\paragraph{\paperrevision{Feature flatness as a block-level reliability signal.}}
\newcommand{\ProxyAllMinDepth}{0.878}

\paperrevision{Motivated by these observations, we introduce \emph{channel perceptual uncertainty} (CPU), a measure of feature flatness defined in Section~\ref{sec:method}.
We compare flatness with other feature- and image-level proxies for distinguishing correct from incorrect predictions.
Averaged over eight backbones on Luminous and Diverse, first-block flatness achieves $\mathrm{AUROC}_{\mathrm{SRM}}=\ProxyFEAreaEarly{}$ on \viewFE{} scenes, versus \ProxyFEMsp{} for MSP (Fig.~\ref{fig:raw-validation-proxies}).
Among the proxies measured at every block, flat area has the highest minimum AUROC across depths on \viewAll{} scenes (\ProxyAllMinDepth{}; Appendix~E.2). Comparing summaries at the same locations, the residual-based area improves mean within-scene AUROC by 3.9 points over activation-magnitude area. Residual median and flat area differ by only 0.13 points on average; the area additionally identifies what fraction of the map falls below a fixed reference. These are single-block validation scores, not temperature-scaled test results.}

\section{\estimator{}: Model-Specific Image Quality Estimation}

\label{sec:method}
    
\begin{figure*}[t]
    \centering
    \begin{subfigure}{\textwidth}
        \centering
        \includegraphics[width=\textwidth]{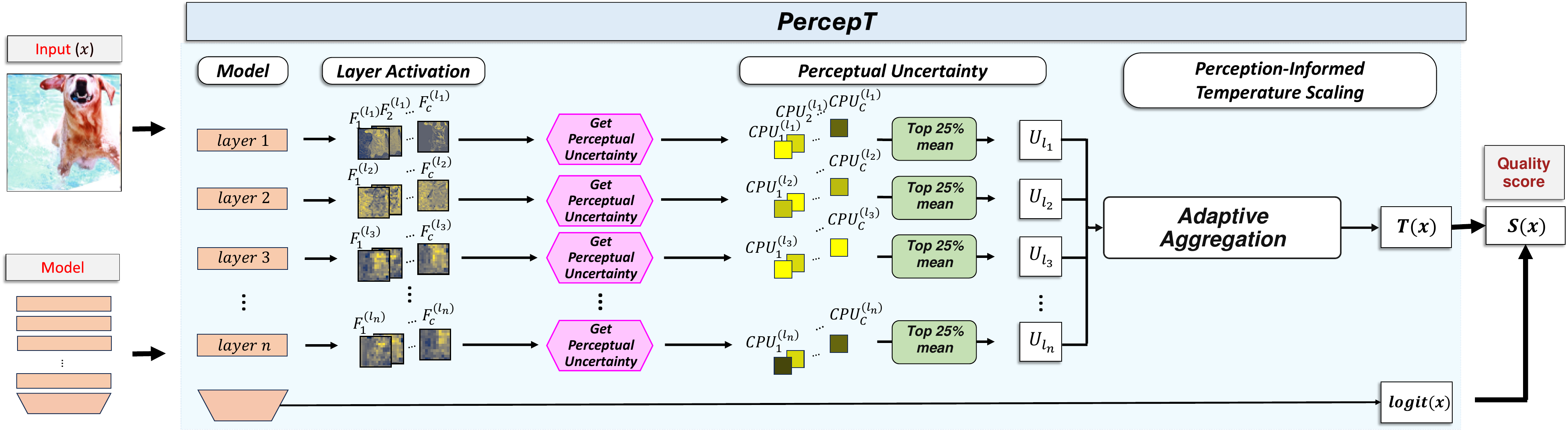}
        \caption{\riskedit{Perception-informed temperature scaling. Adaptive aggregation combines the upper-tail ranks from each block's clean empirical CDF (eCDF) with a one-sided Fisher sum to set the temperature for each image.}}
        \label{fig:pipeline_a}
    \end{subfigure}
    \begin{subfigure}{0.58\textwidth}
        \centering
        \includegraphics[width=\textwidth]{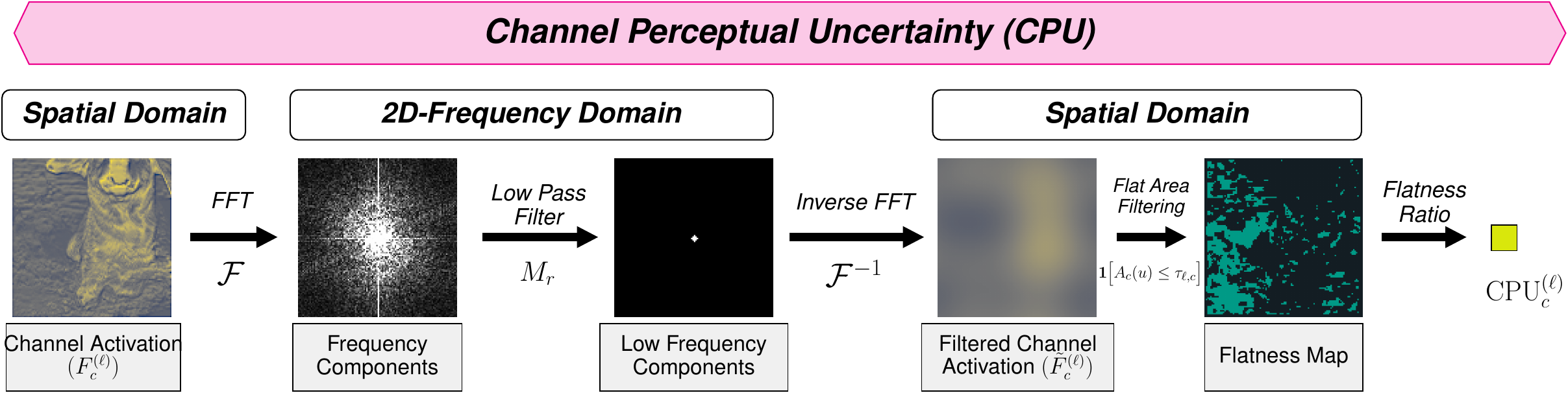}
        \caption{Channel perceptual uncertainty. $A_c(u)$ averages the absolute residual $|F_c-\tilde F_c|$ over the $3\!\times\!3$ neighborhood of $u$. For block $\ell$ and channel $c$, $\tau_{\ell,c}$ is the 25th percentile of $A_c$ across clean reference images and spatial positions. Green marks $A_c(u)\leq\tau_{\ell,c}$. The green fraction gives the channel score (20.2\% here).}
        \label{fig:pipeline_b}
    \end{subfigure}\hfill%
    \begin{subfigure}{0.38\textwidth}
        \centering
        \includegraphics[width=\textwidth]{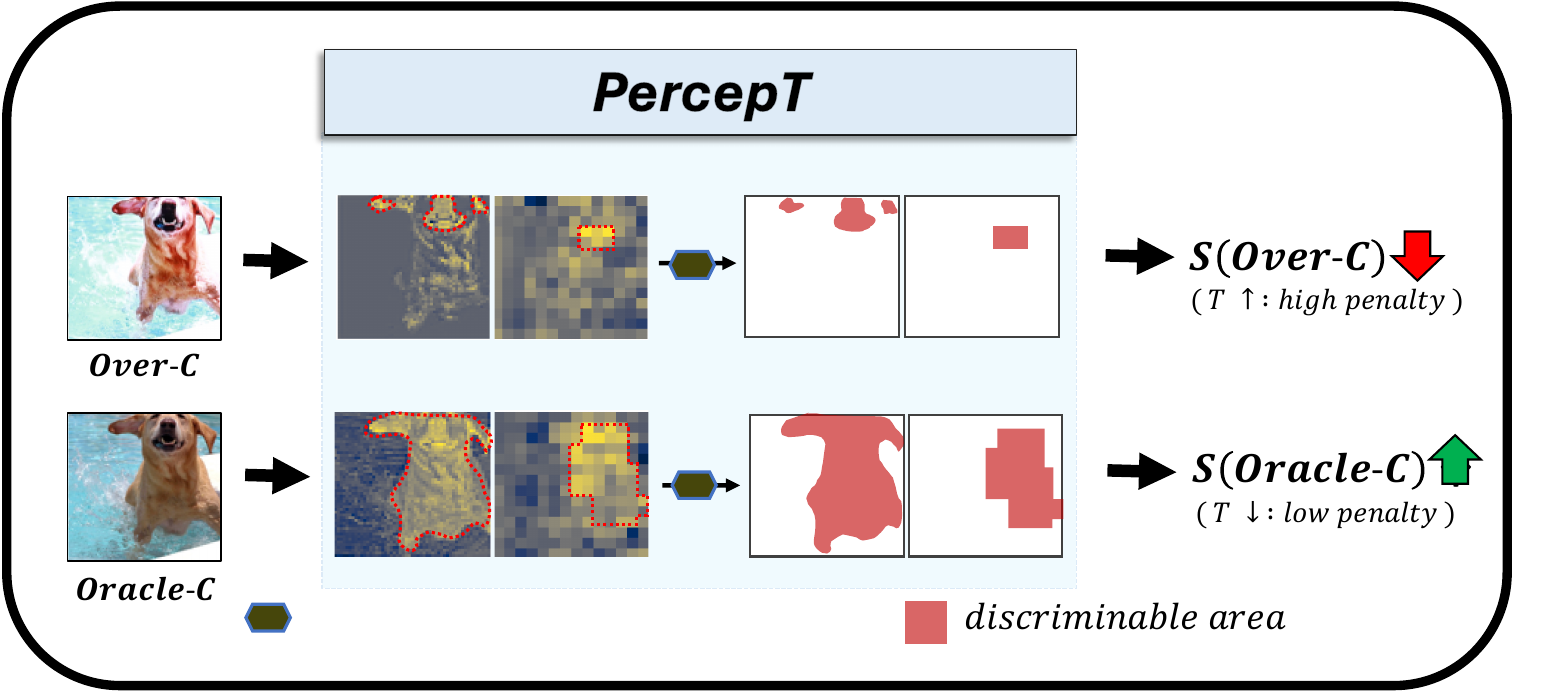}
        \caption{Perceptual uncertainty penalty. Arrows indicate relative ranking across captures; neither temperature sharpens the logits.}
        \label{fig:pipeline_c}
    \end{subfigure}
    
    \caption{\scopeedit{\estimator{} pipeline for perception-informed quality estimation for a frozen classifier.}}
    
    \label{fig:pipeline}
\end{figure*}

\scopeedit{\estimator{} (\textbf{Percep}tion \textbf{T}est for Neural Networks) estimates whether a frozen classifier will recognize an image correctly. Motivated by Sec.~\ref{sec:preliminary}, we measure feature flatness as a proxy for perceptual uncertainty. Combined with the final logits, it yields a model-specific quality score for ranking captures of the same scene.}
\paperrevision{We observe the spatial output of each complete repeated block once, so each block contributes one measurement regardless of its internal operations. We combine the block scores to set a separate temperature for each candidate image.}

\subsection{Channel Perceptual Uncertainty (Fig.~\ref{fig:pipeline_b})}
\label{subsec:cpu}

Let $F^{(\ell)}(x) \in \mathbb{R}^{C_\ell \times H_\ell \times W_\ell}$ denote the feature map taken from layer $\ell$ for input $x$. \paperrevision{Appendix~F.2 describes how we recover this grid for transformer blocks.}
\paperrevision{The low-pass reconstruction captures broad spatial changes.}
Specifically, we map each 2D channel activation to the frequency domain, apply a circular mask $M_r$ that retains only low-frequency components, and reconstruct the filtered activation via inverse Fourier transform:
\begin{equation}
\tilde{F}^{(\ell)}_c
=
\mathcal{F}^{-1}
\left(
M_r \odot \mathcal{F}(F^{(\ell)}_c)
\right),
\end{equation}
where $\odot$ denotes element-wise multiplication.
\paperrevision{With cutoff $r=2$ Fourier bins, we average the absolute residual over a $3\times3$ neighborhood $\mathcal N(u)$ with circular padding. Omitting $\ell$ and $x$,}
\begin{equation}
\paperrevision{D_c(u)=\big|F_c(u)-\tilde F_c(u)\big|,\qquad
 A_c(u)=\frac{1}{9}\sum_{v\in\mathcal N(u)}D_c(v).}
\label{eq:main-local-residual}
\end{equation}
\paperrevision{For each block and channel, we fix $\tau_{\ell,c}$ at the $Q$th percentile ($Q=25$) of $A_c$ across clean reference images and spatial locations. Channel perceptual uncertainty is the fraction of locations at or below that threshold:}
\begin{equation}
\paperrevision{\mathrm{CPU}^{(\ell)}_c(x)=
 \frac{1}{H_\ell W_\ell}\sum_u \mathbf{1}\!\left[A_c(u)\leq\tau_{\ell,c}\right].}
\label{eq:main-channel-area}
\end{equation}
\paperrevision{Once a location exceeds the threshold, its magnitude has no further weight in the count.}
\archchange{In the sensitivity study (Appendix~D.2, Table~S24), tuning the radius and window per backbone improved mean balanced selection accuracy by only 0.15 percentage points on held-out scenes. We therefore use $r=2$ and a $3\times3$ window for all models.}
\subsection{Layer-wise Perceptual Uncertainty}
\label{subsec:layer_uncertainty}

To capture degradation confined to a subset of channels, we average the largest channel flat fractions.
For layer $\ell$, let $\mathcal{T}^{(\ell)}_p(x)$ denote the $m_\ell$ channels with the largest CPU values, \paperrevision{where $p=0.25$ and $m_\ell=\lceil p C_\ell\rceil$.}
The layer-wise perceptual uncertainty is defined as
\begin{equation}
U_\ell(x)
=
\frac{1}{m_\ell}
\sum_{c \in \mathcal{T}^{(\ell)}_p(x)}
\mathrm{CPU}^{(\ell)}_c(x).
\end{equation}
\paperrevision{A larger $U_\ell(x)$ means that weak local variation covers more of the spatial grid in the selected channels.}
\archchange{We chose the quartiles from a stable range: varying both settings from 20 to 30\% in five-point steps changed mean validation \viewFE{} AUROC by at most 0.14 points on the two development models (Appendix~D.2, Table~S25).}

\subsubsection{Behavior across layers and SRM views.}
To verify whether the proposed uncertainty captures the intended feature-level degradation, we analyze layer-wise uncertainty scores across three SRM views: \viewFE{}, \viewSucc{}, and \textit{All}.
Here, \viewSucc{} denotes scenarios where confidence-based SRM selects a correct variant, while \textit{All} contains all scenarios.
Within each view, we compare three sample groups:
\textit{Failed}, incorrectly predicted variants;
\textit{Oracle}, correctly predicted variants, i.e., oracle-correct options;
and \textit{Reference}, the source-domain counterpart without covariate shift.
\paperrevision{Across the displayed EfficientNet-B0 stages, flatness distinguishes \textit{Failed} from \textit{Oracle} captures more reliably than final MSP within \viewFE{} scenes (Fig.~\ref{fig:preliminary_boxplot_en}).
The difference is already visible at the first block, where failed captures tend to have greater flat area even as the two groups overlap in final confidence (Fig.~\ref{fig:layer-wise-uncertainty-dist}).
We observe the same within-scene ranking advantage on ResNet, SwinV2, and ViT backbones (Appendix~F.1).}

\subsection{Aggregating Uncertainty Across Blocks}
\label{subsec:adaptive_agg}

\paperrevision{For block $\ell$, let $\mathcal R_\ell$ contain the $N$ clean reference values of $U_\ell$. We use the same 1,000 clean originals for thresholds and ranks (reference size: Appendix~C.3). For a candidate $x$, let $n_{>}$ and $n_{=}$ count the reference values above and equal to $U_\ell(x)$, respectively. Its smoothed upper-tail rank is}
\begin{equation}
\paperrevision{q_\ell(x)=\frac{n_{>}+\tfrac12 n_{=}+\tfrac12}{N+1}.}
\label{eq:main-flat-rank}
\end{equation}
\paperrevision{An unusually large flat area gives a small $q_\ell(x)$. We combine evidence across the set $\mathcal L$ of observed spatial blocks with a one-sided Fisher sum:}
\begin{equation}
\paperrevision{U(x)=-2\sum_{\ell\in\mathcal L}\log q_\ell(x).}
\label{eq:main-fisher}
\end{equation}
\paperrevision{The main configuration includes every complete repeated spatial block. The pooled classifier input contributes only through the logits.}
\archchange{Appendix~D.3 compares Fisher sum and mean; Appendix~D.2.3 tests the temperature scaling strength $\lambda_s$.}

\subsection{Computing the Image Quality Score}
\label{subsec:percept_score}

Let $g_i(x)$ be the logit of class $i$.
We convert the aggregated perceptual uncertainty $U(x)$ into an input-adaptive temperature:
\begin{equation}
T(x)=\max(1+\lambda_s U(x),1),
\end{equation}
\paperrevision{where $\lambda_s=1$ for the main results. Since $0<q_\ell(x)<1$, the penalty is nonnegative and $T(x)\geq 1$.}
The final \estimator{} quality score is
\begin{equation}
S_{\estimator}(x)=
\max_i
\left[
\operatorname{softmax}\!\left(\frac{g(x)}{T(x)}\right)
\right]_i .
\end{equation}
\scopeedit{Larger perceptual uncertainty lowers the quality score by softening the logits. Each image is scored independently using fixed clean statistics. Within a scene, we rank these scores to estimate which captures the classifier will recognize correctly and select the highest-scoring one.}

\newcommand{\abActPool}{58.64}
\newcommand{\abActScene}{58.40}
\newcommand{\abAllAvg}{74.35}
\newcommand{\abAllSum}{74.36}
\newcommand{\abAreaPool}{68.97}
\newcommand{\abAreaScene}{68.69}
\newcommand{\abBalancedAvg}{65.71}
\newcommand{\abBalancedSum}{66.87}
\newcommand{\abBaseFull}{82.52}
\newcommand{\abBaseQuarter}{77.47}
\newcommand{\abDcPool}{45.04}
\newcommand{\abDcScene}{46.13}
\newcommand{\abDiverseAllAvg}{61.56}
\newcommand{\abDiverseAllSum}{61.63}
\newcommand{\abDiverseFEAvg}{31.00}
\newcommand{\abDiverseFESum}{33.68}
\newcommand{\abDiverseSucceedAvg}{95.97}
\newcommand{\abDiverseSucceedSum}{95.16}
\newcommand{\abEffFull}{81.61}
\newcommand{\abEffQuarter}{81.32}
\newcommand{\abFEAvg}{34.31}
\newcommand{\abFESum}{37.29}
\newcommand{\abGiantFull}{82.63}
\newcommand{\abGiantQuarter}{68.42}
\newcommand{\abHundredAvgDelta}{-1.30}
\newcommand{\abHundredAvgHigh}{-0.81}
\newcommand{\abHundredAvgLow}{-1.78}
\newcommand{\abHundredFEAvg}{26.50}
\newcommand{\abHundredFESum}{27.46}
\newcommand{\abHundredMobileAda}{34.00}
\newcommand{\abHundredPrevious}{75.72}
\newcommand{\abHundredSelected}{76.32}
\newcommand{\abLuminousAllAvg}{87.14}
\newcommand{\abLuminousAllSum}{87.09}
\newcommand{\abLuminousFEAvg}{37.62}
\newcommand{\abLuminousFESum}{40.89}
\newcommand{\abLuminousSucceedAvg}{98.27}
\newcommand{\abLuminousSucceedSum}{97.75}
\newcommand{\abRefClean}{39.94}
\newcommand{\abRefDiverse}{41.00}
\newcommand{\abRefLuminous}{38.47}
\newcommand{\abSamCDelta}{-1.19}
\newcommand{\abSamPDelta}{+0.86}
\newcommand{\abSelectBzero}{80.03}
\newcommand{\abSelectHigh}{79.45}
\newcommand{\abSelectLow}{79.31}
\newcommand{\abSelectMean}{79.43}
\newcommand{\abSelectSwin}{78.84}
\newcommand{\abSelectedDepthMax}{16/17}
\newcommand{\abSelectedDepthMin}{11/24}
\newcommand{\abSeventeenDivDelta}{+2.19}
\newcommand{\abSeventeenDivHigh}{2.49}
\newcommand{\abSeventeenDivLow}{1.89}
\newcommand{\abSeventeenLumDelta}{+1.37}
\newcommand{\abSeventeenLumHigh}{1.73}
\newcommand{\abSeventeenLumLow}{1.01}
\newcommand{\abSucceedAvg}{97.12}
\newcommand{\abSucceedSum}{96.45}
\newcommand{\abTenAvgDelta}{+0.99}
\newcommand{\abTenAvgHigh}{1.34}
\newcommand{\abTenAvgLow}{0.64}
\newcommand{\abTenFEAvg}{37.46}
\newcommand{\abTenFESum}{42.98}
\newcommand{\abTenMobileAda}{24.36}
\newcommand{\abTenPrevious}{87.81}
\newcommand{\abTenSelected}{87.89}
\newcommand{\abTinyWithinOne}{6}
\newcommand{\abWithinOne}{10}
\newcommand{\abYoloCDelta}{+0.89}
\newcommand{\abYoloPDelta}{+0.31}

\section{Experiments}
\label{sec:experiments}

\scopeedit{We evaluate model-specific quality estimation under real-world covariate shifts by ranking correctly and incorrectly classified captures within each scene. Sections~\ref{sec:performance-report} and~\ref{sec:cost-efficiency} report selection and risk-ranking performance and cost. Section~\ref{sec:ablation} outlines the design ablations used to assess \estimator{}'s generalizability and practical utility.}

\paragraph{\paperrevision{Experimental Setup.}}
\label{sec:experimental-setup}
\paperrevision{To assess generalization across architectures, model sizes, and pretraining datasets, we evaluate 13 classifiers (4.3M to 1.1B parameters), from lightweight CNNs~\cite{resnet,efficientnet} to vision transformers with global or windowed attention~\cite{vit,deit,swin,swinv2} and vision foundation models~\cite{openclip,dinov2}.
Their backbones were pretrained on \href{https://doi.org/10.1007/s11263-015-0816-y}{ImageNet-1K} (IN-1K)~\cite{ilsvrc}, \href{https://laion.ai/blog/laion-5b/}{LAION-2B} (L-2B)~\cite{laion5b}, or \href{https://github.com/facebookresearch/dinov2/blob/main/MODEL_CARD.md}{LVD-142M} (L-142M)~\cite{dinov2}.
Nine classifiers have 1,000-class IN-1K heads and four have 200-class \href{https://cs231n.stanford.edu/reports/2015/pdfs/yle_project.pdf}{Tiny-ImageNet} (TIN) heads~\cite{tinyimagenet}.
We evaluate all 13 on the same 200 classes in the ImageNet-ES \href{https://github.com/Edw2n/ImageNet-ES}{Luminous}~\cite{es} and \href{https://github.com/Edw2n/Lens}{Diverse}~\cite{adaptivecamera} test sets, using selection accuracy and the within-scene risk metrics (AUROC, AUPR and AURC) defined in Sec.~\ref{sec:preliminary} (Appendix~A).
For \textbf{Balanced} results, we weight MSP successes (Succeed) and recoverable failures (FE) equally within each benchmark, then average the Luminous and Diverse scores.}

\paragraph{\paperrevision{Risk Estimation Baselines.}}
\paperrevision{We compare \estimator{} with 13 confidence and out-of-distribution (OOD) baselines (Table~\ref{tab:balanced-performance}). Appendix~E.1 reports seven image-level controls separately.
To reflect a realistic deployment setting, we select methods that operate in unknown environments without test-time training and use only clean source references when needed.
MSP~\cite{msp}, temperature-scaled MSP~\cite{guo2017calibration} (MSP~+~TS), MaxLogit~\cite{maxlogit}, Energy~\cite{energy}, and negative entropy~\cite{shannon} score classifier outputs.
ODIN~\cite{odin} and AdaScale~\cite{adascale} (the logit-scaling variant) perturb inputs; ReAct~\cite{react} and ASH-B~\cite{ash} shape final feature representations; kNN~\cite{knn}, Mahalanobis~\cite{mahalanobis}, and ViM~\cite{vim} compare these representations with clean references.
At intermediate layers, ATS~\cite{ats} scores deviations in mean rectified activation, whereas \estimator{} measures spatial flatness. Appendix~A describes the protocol for the baseline experiments.}

\begin{table*}[t]\centering
\caption{\textbf{Balanced selection accuracy and within-scene AUROC (\%).} Luminous and Diverse receive equal weight. Succeed and FE receive equal weight. MSP selection accuracy is 50\% by construction. Each checkpoint contributes equally to the overall mean. Bold and underline mark the best and second distinct values among the methods shown in each panel, after rounding.}
\label{tab:balanced-selection}
\label{tab:balanced-performance}
\begingroup\fontsize{7.1}{9.1}\selectfont\setlength{\tabcolsep}{1.22pt}
\newcommand{\tabscorefont}{\fontfamily{phv}\fontseries{c}\selectfont\def\bfseries{\fontseries{bc}\selectfont}}
\newcommand{\tabscore}[1]{{\tabscorefont #1}}
\newcommand{\methodhead}[1]{\makebox[1.6em][c]{\rotatebox{90}{#1}}}
\begin{tabular*}{\textwidth}{@{\extracolsep{\fill}}lrrr@{\hspace{4pt}}*{13}{r}@{\hspace{7pt}}*{14}{r}@{}}\toprule
\multicolumn{4}{l}{\textbf{Model architecture}} & \multicolumn{13}{c}{\textbf{Selection Accuracy} $\uparrow$} & \multicolumn{14}{c}{\textbf{$\mathrm{AUROC}_{\mathrm{SRM}}$} $\uparrow$} \\
\cmidrule(lr){1-4}\cmidrule(lr){5-17}\cmidrule(lr){18-31}
Model & \rotatebox{90}{Source acc. (\%)} & \rotatebox{90}{Pretraining} & \rotatebox{90}{Params} & \methodhead{MSP + TS~\cite{guo2017calibration}} & \methodhead{MaxLogit~\cite{maxlogit}} & \methodhead{Energy~\cite{energy}} & \methodhead{NegEntropy~\cite{shannon}} & \methodhead{ODIN~\cite{odin}} & \methodhead{AdaScale~\cite{adascale}} & \methodhead{ReAct~\cite{react}} & \methodhead{ASH~\cite{ash}} & \methodhead{kNN~\cite{knn}} & \methodhead{Mahalanobis~\cite{mahalanobis}} & \methodhead{ViM~\cite{vim}} & \methodhead{ATS~\cite{ats}} & \methodhead{\textbf{\estimator{} (Ours)}} & \methodhead{MSP~\cite{msp}} & \methodhead{MSP + TS~\cite{guo2017calibration}} & \methodhead{MaxLogit~\cite{maxlogit}} & \methodhead{Energy~\cite{energy}} & \methodhead{NegEntropy~\cite{shannon}} & \methodhead{ODIN~\cite{odin}} & \methodhead{AdaScale~\cite{adascale}} & \methodhead{ReAct~\cite{react}} & \methodhead{ASH~\cite{ash}} & \methodhead{kNN~\cite{knn}} & \methodhead{Mahalanobis~\cite{mahalanobis}} & \methodhead{ViM~\cite{vim}} & \methodhead{ATS~\cite{ats}} & \methodhead{\textbf{\estimator{} (Ours)}} \\ \midrule
\addlinespace[1.4pt]
\multicolumn{31}{@{}l@{}}{\textbf{Fine-tuned on ImageNet-1K (1,000 classes)}} \\[1.2pt]
ResNet-152~\cite{resnet} & \tabscore{87.8} & \tabscore{IN-1K} & \tabscore{60M} & \tabscore{51.3} & \tabscore{56.3} & \tabscore{56.7} & \tabscore{53.0} & \tabscore{57.1} & \tabscore{58.6} & \tabscore{56.7} & \tabscore{58.4} & \tabscore{57.4} & \tabscore{20.2} & \tabscore{48.7} & \tabscore{\underline{59.9}} & \tabscore{\textbf{61.3}} & \tabscore{80.1} & \tabscore{80.3} & \tabscore{80.8} & \tabscore{79.3} & \tabscore{80.2} & \tabscore{83.3} & \tabscore{83.7} & \tabscore{83.0} & \tabscore{83.9} & \tabscore{\underline{84.1}} & \tabscore{55.9} & \tabscore{75.8} & \tabscore{84.0} & \tabscore{\textbf{84.4}} \\
EfficientNet-B0~\cite{efficientnet} & \tabscore{88.2} & \tabscore{IN-1K} & \tabscore{5M} & \tabscore{50.7} & \tabscore{52.8} & \tabscore{53.4} & \tabscore{52.4} & \tabscore{54.4} & \tabscore{57.4} & \tabscore{52.2} & \tabscore{51.1} & \tabscore{53.2} & \tabscore{9.2} & \tabscore{19.6} & \tabscore{\underline{62.9}} & \tabscore{\textbf{63.3}} & \tabscore{79.2} & \tabscore{78.8} & \tabscore{79.8} & \tabscore{79.0} & \tabscore{80.2} & \tabscore{80.3} & \tabscore{81.1} & \tabscore{72.9} & \tabscore{69.9} & \tabscore{79.8} & \tabscore{29.5} & \tabscore{39.0} & \tabscore{\underline{84.1}} & \tabscore{\textbf{84.2}} \\
SwinV2-T~\cite{swinv2} & \tabscore{90.6} & \tabscore{IN-1K} & \tabscore{28M} & \tabscore{51.8} & \tabscore{51.3} & \tabscore{52.0} & \tabscore{51.5} & \tabscore{50.1} & \tabscore{55.2} & \tabscore{52.7} & \tabscore{11.3} & \tabscore{50.4} & \tabscore{39.7} & \tabscore{42.5} & \tabscore{\underline{62.1}} & \tabscore{\textbf{67.1}} & \tabscore{78.0} & \tabscore{77.8} & \tabscore{77.8} & \tabscore{75.4} & \tabscore{77.7} & \tabscore{78.3} & \tabscore{77.2} & \tabscore{74.3} & \tabscore{33.7} & \tabscore{75.6} & \tabscore{54.9} & \tabscore{56.1} & \tabscore{\underline{83.8}} & \tabscore{\textbf{85.5}} \\
SwinV2-S~\cite{swinv2} & \tabscore{91.7} & \tabscore{IN-1K} & \tabscore{50M} & \tabscore{51.4} & \tabscore{53.7} & \tabscore{54.2} & \tabscore{52.7} & \tabscore{49.9} & \tabscore{56.1} & \tabscore{55.5} & \tabscore{37.4} & \tabscore{51.1} & \tabscore{37.0} & \tabscore{46.3} & \tabscore{\underline{62.7}} & \tabscore{\textbf{65.6}} & \tabscore{78.0} & \tabscore{77.9} & \tabscore{77.9} & \tabscore{75.5} & \tabscore{78.0} & \tabscore{78.5} & \tabscore{77.7} & \tabscore{73.7} & \tabscore{48.2} & \tabscore{70.9} & \tabscore{52.8} & \tabscore{58.1} & \tabscore{\underline{84.4}} & \tabscore{\textbf{85.3}} \\
SwinV2-B~\cite{swinv2} & \tabscore{91.9} & \tabscore{IN-1K} & \tabscore{88M} & \tabscore{51.6} & \tabscore{52.4} & \tabscore{52.6} & \tabscore{51.6} & \tabscore{53.7} & \tabscore{55.6} & \tabscore{53.7} & \tabscore{27.4} & \tabscore{52.5} & \tabscore{46.6} & \tabscore{49.4} & \tabscore{\underline{64.1}} & \tabscore{\textbf{67.4}} & \tabscore{79.3} & \tabscore{79.3} & \tabscore{79.2} & \tabscore{77.0} & \tabscore{78.8} & \tabscore{79.8} & \tabscore{78.8} & \tabscore{75.0} & \tabscore{57.1} & \tabscore{76.3} & \tabscore{53.1} & \tabscore{57.0} & \tabscore{\underline{84.3}} & \tabscore{\textbf{85.8}} \\
ViT-B/16~\cite{vit} & \tabscore{90.4} & \tabscore{IN-1K} & \tabscore{86.6M} & \tabscore{51.3} & \tabscore{54.0} & \tabscore{54.0} & \tabscore{53.0} & \tabscore{52.6} & \tabscore{57.7} & \tabscore{54.5} & \tabscore{36.1} & \tabscore{49.1} & \tabscore{35.3} & \tabscore{42.2} & \tabscore{\underline{64.4}} & \tabscore{\textbf{67.2}} & \tabscore{84.0} & \tabscore{84.0} & \tabscore{84.0} & \tabscore{82.2} & \tabscore{83.7} & \tabscore{83.1} & \tabscore{81.5} & \tabscore{81.3} & \tabscore{57.6} & \tabscore{67.6} & \tabscore{42.5} & \tabscore{49.6} & \tabscore{\underline{85.4}} & \tabscore{\textbf{87.1}} \\
OpenCLIP-b~\cite{openclip} & \tabscore{94.3} & \tabscore{L-2B} & \tabscore{87M} & \tabscore{51.9} & \tabscore{54.2} & \tabscore{54.8} & \tabscore{52.3} & \tabscore{51.0} & \tabscore{58.7} & \tabscore{55.3} & \tabscore{48.0} & \tabscore{31.1} & \tabscore{40.8} & \tabscore{50.4} & \tabscore{\underline{64.7}} & \tabscore{\textbf{68.4}} & \tabscore{80.1} & \tabscore{79.5} & \tabscore{80.4} & \tabscore{80.3} & \tabscore{80.9} & \tabscore{74.7} & \tabscore{81.2} & \tabscore{79.5} & \tabscore{66.3} & \tabscore{46.7} & \tabscore{50.0} & \tabscore{57.8} & \tabscore{\underline{84.7}} & \tabscore{\textbf{85.8}} \\
DINOv2-b~\cite{dinov2} & \tabscore{93.6} & \tabscore{L-142M} & \tabscore{90M} & \tabscore{50.5} & \tabscore{61.4} & \tabscore{62.5} & \tabscore{54.6} & \tabscore{60.4} & \tabscore{68.7} & \tabscore{60.7} & \tabscore{10.7} & \tabscore{68.6} & \tabscore{65.2} & \tabscore{68.0} & \tabscore{\underline{69.7}} & \tabscore{\textbf{73.3}} & \tabscore{78.8} & \tabscore{78.9} & \tabscore{81.7} & \tabscore{82.5} & \tabscore{80.8} & \tabscore{81.7} & \tabscore{83.6} & \tabscore{81.0} & \tabscore{44.5} & \tabscore{\underline{85.1}} & \tabscore{83.4} & \tabscore{84.9} & \tabscore{82.8} & \tabscore{\textbf{86.0}} \\
DINOv2-g~\cite{dinov2} & \tabscore{94.7} & \tabscore{L-142M} & \tabscore{1.1B} & \tabscore{50.8} & \tabscore{62.2} & \tabscore{64.1} & \tabscore{54.8} & \tabscore{66.4} & \tabscore{\underline{68.4}} & \tabscore{65.8} & \tabscore{30.5} & \tabscore{62.6} & \tabscore{51.8} & \tabscore{67.8} & \tabscore{\textbf{71.1}} & \tabscore{\textbf{71.1}} & \tabscore{79.6} & \tabscore{79.8} & \tabscore{82.6} & \tabscore{83.3} & \tabscore{81.3} & \tabscore{\underline{83.9}} & \tabscore{83.7} & \tabscore{\underline{83.9}} & \tabscore{49.7} & \tabscore{80.1} & \tabscore{66.2} & \tabscore{83.0} & \tabscore{83.5} & \tabscore{\textbf{84.7}} \\
\cmidrule{1-31}
\capturemeanband{E9F3F9}
\multicolumn{4}{c}{\textbf{Mean (9 models)}} & \tabscore{51.3} & \tabscore{55.4} & \tabscore{56.0} & \tabscore{52.9} & \tabscore{55.1} & \tabscore{59.6} & \tabscore{56.3} & \tabscore{34.5} & \tabscore{52.9} & \tabscore{38.4} & \tabscore{48.3} & \tabscore{\underline{64.6}} & \tabscore{\textbf{67.2}} & \tabscore{79.7} & \tabscore{79.6} & \tabscore{80.5} & \tabscore{79.4} & \tabscore{80.2} & \tabscore{80.4} & \tabscore{81.0} & \tabscore{78.3} & \tabscore{56.8} & \tabscore{74.0} & \tabscore{54.3} & \tabscore{62.4} & \tabscore{\underline{84.1}} & \tabscore{\textbf{85.4}} \\
\midrule
\addlinespace[1.4pt]
\multicolumn{31}{@{}l@{}}{\textbf{Fine-tuned on Tiny-ImageNet (200 classes)}} \\[1.2pt]
ResNet-18~\cite{resnet} & \tabscore{80.4} & \tabscore{IN-1K} & \tabscore{11.3M} & \tabscore{51.0} & \tabscore{53.8} & \tabscore{55.9} & \tabscore{54.4} & \tabscore{56.4} & \tabscore{56.8} & \tabscore{55.5} & \tabscore{55.0} & \tabscore{46.1} & \tabscore{2.1} & \tabscore{7.3} & \tabscore{\underline{58.3}} & \tabscore{\textbf{59.6}} & \tabscore{82.9} & \tabscore{82.5} & \tabscore{84.0} & \tabscore{84.9} & \tabscore{84.3} & \tabscore{84.6} & \tabscore{84.2} & \tabscore{\underline{85.0}} & \tabscore{84.5} & \tabscore{79.8} & \tabscore{19.0} & \tabscore{24.2} & \tabscore{84.7} & \tabscore{\textbf{85.1}} \\
EfficientNet-B0~\cite{efficientnet} & \tabscore{84.9} & \tabscore{IN-1K} & \tabscore{4.3M} & \tabscore{50.2} & \tabscore{55.5} & \tabscore{57.1} & \tabscore{53.9} & \tabscore{56.5} & \tabscore{59.7} & \tabscore{55.8} & \tabscore{55.8} & \tabscore{52.3} & \tabscore{3.7} & \tabscore{9.9} & \tabscore{\underline{60.3}} & \tabscore{\textbf{62.6}} & \tabscore{82.1} & \tabscore{81.7} & \tabscore{83.4} & \tabscore{84.0} & \tabscore{83.7} & \tabscore{83.1} & \tabscore{84.8} & \tabscore{83.4} & \tabscore{77.9} & \tabscore{81.3} & \tabscore{26.4} & \tabscore{35.2} & \tabscore{\underline{85.3}} & \tabscore{\textbf{86.0}} \\
Swin-B~\cite{swin} & \tabscore{93.7} & \tabscore{IN-1K} & \tabscore{86.9M} & \tabscore{50.6} & \tabscore{56.0} & \tabscore{56.9} & \tabscore{54.2} & \tabscore{56.8} & \tabscore{57.5} & \tabscore{57.6} & \tabscore{30.0} & \tabscore{48.5} & \tabscore{44.1} & \tabscore{49.2} & \tabscore{\underline{66.2}} & \tabscore{\textbf{67.5}} & \tabscore{80.1} & \tabscore{79.9} & \tabscore{80.9} & \tabscore{81.3} & \tabscore{81.2} & \tabscore{81.4} & \tabscore{81.7} & \tabscore{81.4} & \tabscore{54.8} & \tabscore{60.2} & \tabscore{50.3} & \tabscore{57.0} & \tabscore{\underline{85.0}} & \tabscore{\textbf{85.4}} \\
DeiT~\cite{deit} & \tabscore{89.3} & \tabscore{IN-1K} & \tabscore{86M} & \tabscore{51.8} & \tabscore{51.2} & \tabscore{52.2} & \tabscore{51.3} & \tabscore{52.2} & \tabscore{55.7} & \tabscore{53.5} & \tabscore{38.5} & \tabscore{44.5} & \tabscore{24.4} & \tabscore{22.1} & \tabscore{\underline{62.0}} & \tabscore{\textbf{63.0}} & \tabscore{79.0} & \tabscore{78.9} & \tabscore{78.9} & \tabscore{77.6} & \tabscore{79.1} & \tabscore{78.6} & \tabscore{79.6} & \tabscore{77.7} & \tabscore{48.5} & \tabscore{62.9} & \tabscore{40.9} & \tabscore{43.4} & \tabscore{\underline{80.8}} & \tabscore{\textbf{82.4}} \\
\cmidrule{1-31}
\capturemeanband{E9F3F9}
\multicolumn{4}{c}{\textbf{Mean (4 models)}} & \tabscore{50.9} & \tabscore{54.1} & \tabscore{55.5} & \tabscore{53.4} & \tabscore{55.5} & \tabscore{57.4} & \tabscore{55.6} & \tabscore{44.8} & \tabscore{47.9} & \tabscore{18.6} & \tabscore{22.1} & \tabscore{\underline{61.7}} & \tabscore{\textbf{63.2}} & \tabscore{81.0} & \tabscore{80.7} & \tabscore{81.8} & \tabscore{82.0} & \tabscore{82.1} & \tabscore{81.9} & \tabscore{82.6} & \tabscore{81.9} & \tabscore{66.4} & \tabscore{71.0} & \tabscore{34.2} & \tabscore{40.0} & \tabscore{\underline{83.9}} & \tabscore{\textbf{84.7}} \\
\midrule
\capturemeanband{CDE3F1}
\multicolumn{4}{c}{\textbf{Overall mean (13 models)}} & \tabscore{51.1} & \tabscore{55.0} & \tabscore{55.9} & \tabscore{53.0} & \tabscore{55.2} & \tabscore{58.9} & \tabscore{56.1} & \tabscore{37.7} & \tabscore{51.3} & \tabscore{32.3} & \tabscore{40.3} & \tabscore{\underline{63.7}} & \tabscore{\textbf{65.9}} & \tabscore{80.1} & \tabscore{79.9} & \tabscore{80.9} & \tabscore{80.2} & \tabscore{80.8} & \tabscore{80.8} & \tabscore{81.5} & \tabscore{79.4} & \tabscore{59.7} & \tabscore{73.1} & \tabscore{48.1} & \tabscore{55.5} & \tabscore{\underline{84.1}} & \tabscore{\textbf{85.2}} \\
\bottomrule\end{tabular*}\endgroup

\par\smallskip{\footnotesize\raggedright IN-1K: ImageNet-1K~\cite{ilsvrc}. TIN: Tiny-ImageNet~\cite{tinyimagenet}. L-2B: LAION-2B~\cite{laion5b}. L-142M: LVD-142M~\cite{dinov2}.\par}
\end{table*}

\begin{figure}[!t]
\centering
\captionsetup{skip=2pt,justification=raggedright,singlelinecheck=false}
\makebox[\linewidth][l]{\includegraphics[width=\dimexpr\linewidth+8pt\relax]{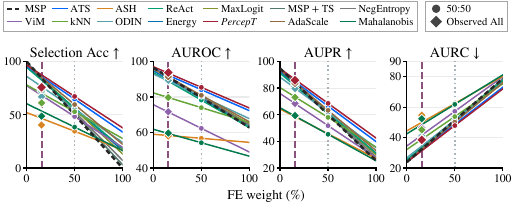}}
\caption{\textbf{Risk estimation performance across FE weights (nine IN-1K classifiers).}}
\label{fig:ratio-sweep}
\par\vspace{4pt}
{\small\bfseries (a) Batch size and inference cost\par}
\vspace{1pt}
\includegraphics[width=\linewidth]{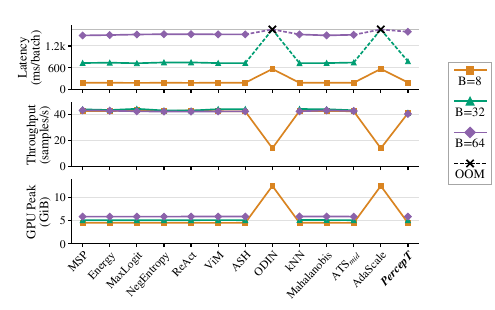}
\par\vspace{2pt}
{\small\bfseries (b) Block coverage, performance and cost\par}
\vspace{1pt}
\includegraphics[width=\linewidth]{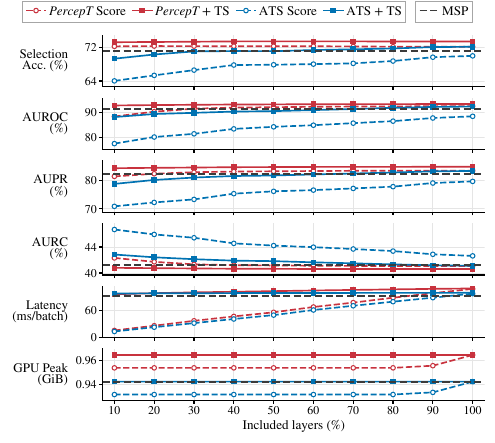}
\caption{\textbf{Cost Efficiency Analysis.} (a) DINOv2-g on an RTX 4090. Batch-colored dashes meet a black cross at the ceiling for out-of-memory runs. (b) All scenes, 13 classifiers, batch size 32. Peak CPU RSS varies little across methods in (a) or across depths within a method in (b). Appendix~C (\emph{Cost Efficiency}) gives CPU memory results and the ATS rank convention.}
\label{fig:cost-lines-dinov2-g}
\label{fig:layer-coverage-all}
\end{figure}

\subsection{Performance on Selection and Risk Ranking}
\label{sec:performance-report}
\label{sec:overall-performance}

\label{sec:robust-selection}
\label{sec:risk-estimation}
\paragraph{\paperrevision{Overall Performance.}}
\label{sec:gain-limits}
\paperrevision{\estimator{} leads all four Balanced metrics on each of the \MainModelCount{} classifiers at the reported precision (tied with ATS on DINOv2-g selection accuracy), and leads these classifier-based baselines on all four means on FE and observed All (Table~\ref{tab:balanced-performance}).
Balanced selection accuracy reaches \textbf{\PairedBalancedOurs\%}, ahead of ATS by \PairedBalancedDelta{} points (paired 95\% CI $[\PairedBalancedLow,\,\PairedBalancedHigh]$) and MSP by \BalancedGainOverMSP{} points.
\riskedit{ATS ranks second on all four Balanced means, but its rank depends on the classifier and metric: on DINOv2-b, for example, $k$NN outranks ATS in AUROC, and \estimator{} leads ATS by \DinoBaseAUROCGap{} points.}}

\paragraph{\paperrevision{Robustness across Scene Mixtures.}}
\label{sec:mixture-sensitivity}
\paperrevision{Across \MainModelCount{} classifiers, \estimator{} recovers \textbf{\PairedFEOurs\%} of MSP failures on FE (\textbf{+\PairedFEDelta{}} points over ATS) and retains \textbf{\MainSucceedAcc\%} of MSP successes, with the best Succeed AUROC and the same rounded AURC as MSP.
At 50:50, its selection gain over ATS is \InKFigureBalancedGap{} points on IN-1K and \TinyHeadFigureBalancedGap{} on TIN.
As FE weight rises on the nine IN-1K classifiers, \estimator{} gains ground over MSP in selection accuracy (Fig.~\ref{fig:ratio-sweep}). It leads in AUROC and AURC at every FE weight and in all four metrics from \InKFigureLeadFrom\% FE onward.
Appendix~B details all four metrics by benchmark (Luminous, Diverse) and scene group (All, FE, Succeed).}

\subsection{Cost Efficiency Analysis}
\label{sec:cost-efficiency}
\paperrevision{An adaptive camera needs rapid feedback to keep a frame or try another exposure~\cite{adaptivecamera}. Image-quality scores are unreliable across corruptions because their relation to correctness can reverse (Appendix~E.1). Logit-based OOD scores require a full forward pass even for frames the camera discards. We measure latency and peak memory relative to MSP and test how early \estimator{} can rank captures (see Appendices~C.1 and~C.2 for the respective protocols). Appendix~C.3 compares setup costs and shows that \estimator{} achieves similar AUROC with 250 or 1,000 source-domain validation images for estimating block ranks.}

\paragraph{Batch latency and memory overhead.}
\label{sec:cost-analysis}
\newcommand{\CostDinoPeakPctMin}{0.007}
\newcommand{\CostDinoPeakPctMax}{0.009}
\newcommand{\CostDinoPeakDeltaMiB}{0.41}
\newcommand{\CostDinoODINRatio}{3.02}
\newcommand{\CostDinoAdaRatio}{3.03}
\newcommand{\CostDinoOverheadMin}{3.8}
\newcommand{\CostDinoOverheadMax}{6.0}
\newcommand{\CostDinoGPU}{4.5}
\newcommand{\CostDinoODINGPU}{12.5}
\newcommand{\CostDinoAdaGPU}{12.5}
\newcommand{\CostDinoAddedMSEight}{8.1}
\newcommand{\CostDinoAddedMSThirtyTwo}{47.2}
\newcommand{\CostDinoAddedMSSixtyFour}{101.3}
\newcommand{\CostDinoMSPOverheadMin}{4.3}
\newcommand{\CostDinoMSPOverheadMax}{6.8}
\newcommand{\CostDinoOtherMax}{2.3}
\newcommand{\CostDinoOtherPeakPct}{0.7}
\newcommand{\CostDinoOtherPeakAtMaxPctMiB}{30.2}
\newcommand{\CostDinoMahalMS}{187.81}
\newcommand{\CostDinoMahalBaseMS}{185.84}
\newcommand{\CostEffOverheadMin}{39.3}
\newcommand{\CostEffOverheadMax}{154.4}
\newcommand{\CostEffGPU}{0.2}
\newcommand{\CostEffODINGPU}{1.5}
\newcommand{\CostEffAdaGPU}{1.5}
\newcommand{\CostEffMahalMS}{10.66}
\newcommand{\CostEffMahalBaseMS}{10.21}

\newcommand{\TinyCostMSPMin}{31.1}
\newcommand{\TinyCostMSPMax}{117.4}
\newcommand{\TinyCostAddedMSMin}{3.6}
\newcommand{\TinyCostAddedMSMax}{5.6}
\newcommand{\TinyCostEightPercepT}{10.86}
\newcommand{\TinyCostEightATS}{7.61}
\newcommand{\TinyCostEightMSP}{4.65}

\paperrevision{On DINOv2-g~\cite{dinov2} (RTX 4090), \estimator{} and the other gradient-free methods incur modest overhead over MSP (Fig.~\ref{fig:cost-lines-dinov2-g}(a)). At batch sizes 8, 32, and 64, \estimator{} adds \CostDinoAddedMSEight, \CostDinoAddedMSThirtyTwo, and \CostDinoAddedMSSixtyFour{} ms per batch (\CostDinoMSPOverheadMin--\CostDinoMSPOverheadMax\%) and \CostDinoPeakDeltaMiB{} MiB of peak GPU memory (\CostDinoPeakPctMin--\CostDinoPeakPctMax\%). For the other gradient-free methods, latency rises by at most \CostDinoOtherMax\% and peak GPU memory by at most \CostDinoOtherPeakPct\% (\CostDinoOtherPeakAtMaxPctMiB{} MiB). ODIN and AdaScale, however, require input gradients and a second forward pass. They take \CostDinoODINRatio{} and \CostDinoAdaRatio{} times as long as MSP at batch size 8 and run out of GPU memory at 32 and 64. Appendix~C.1 extends this analysis to a lightweight EfficientNet-B0 fine-tuned on TIN, where \estimator{} adds \TinyCostAddedMSMin--\TinyCostAddedMSMax{} ms per batch, a larger relative increase over MSP (\TinyCostMSPMin--\TinyCostMSPMax\%).}

\raggedbottom

\paragraph{Early-layer Selection Analysis.}\label{sec:early-layer-selection}
\riskedit{We compare scores available at the same depth, before temperature scaling, with MSP, which requires final logits. On capture-validation FE scenes, flat area has higher depth-averaged within-scene AUROC than mean rectified activation on each of the eight backbones in Fig.~\ref{fig:raw-validation-proxies}; the ATS statistic nevertheless leads at the last block of both SwinV2 models (Supplementary Table~S33). On the separate 13-classifier test set (observed All), \estimator{} Score selects correctly in \textbf{\LayerAllEarlyAcc\%} of scenes using the first 10\% of blocks and \textbf{\LayerAllFullAcc\%} using all blocks. At 40\% coverage, its within-scene AUROC is \LayerAllScoreFortyAUROC{}, versus \LayerAllATSScoreFortyAUROC{} for the raw ATS score and \LayerAllMSPAUROC{} for MSP (Fig.~\ref{fig:layer-coverage-all}(b)). Using 10--40\% of blocks reduces batch latency by \textbf{\LayerEarlyLatencySavingLow--\LayerEarlyLatencySavingHigh\%} versus MSP at batch size~32, with just over 1\% more peak GPU memory. These savings apply when screening stops at the chosen block; predicting the class still requires the rest of the network.}

\subsection{Ablation Study}
\label{sec:ablation}
\scopeedit{To assess transfer, Appendix~D.1 compares classification on CIFAR-10-C, CIFAR-100-C, ImageNet-C, ImageNet-P, and CUB-200-C with mask selection on ADE20K, COCO-C, and COCO-P. Appendix~D.2 examines sensitivity to the Fourier cutoff, window, clean threshold, and channel fraction; Appendix~D.3 compares aggregation and calibration choices.}

\raggedbottom
\section{Conclusion}
\label{sec:conclusion}
\scopeedit{\estimator{} quantifies perceptual uncertainty from the extent of weak spatial detail in intermediate features to estimate whether a frozen classifier will recognize an image correctly. Across \MainModelCount{} classifiers on two capture benchmarks, it ranks first or tied first on all four Balanced metrics at reported precision, recovering \PairedFEOurs\% of recoverable MSP failures while preserving \MainSucceedAcc\% of successes. On observed scenes, the first 10\% of blocks achieve \LayerAllEarlyAcc\% selection accuracy versus \MainAllAccMSP\% for full-forward MSP, with \LayerEarlyLatencySavingHigh\% lower scoring latency (batch 32). These results motivate low-cost, robust early quality assessment in real-time systems. Our main evaluation isolates covariate shifts within fixed scenes. Future work includes jointly assessing uncertainty as scenes and capture conditions change, and using these early signals for real-time sensor control and decision making. Improving transfer across tasks and data domains is another priority, guided by the limitations in Appendix~D.1.}

\clearpage %
\flushbottom
\section*{LLM Usage Statement}
The authors used OpenAI ChatGPT (Codex) and Anthropic Claude to assist with experiment implementation and execution, analysis, and preparation of the experimental section. Codex also assisted with checking exported results against the tables, generating figures, and drafting text. Source-image accuracy and model metadata are attributed separately in the tables. The authors are responsible for the experimental design, verification, interpretations, and final manuscript.

\FloatBarrier
\pretocmd{\endthebibliography}{\bibitem{averly2023unified}
Reza Averly and Wei-Lun Chao.
\newblock Unified out-of-distribution detection: A model-specific perspective.
\newblock In {\em Proceedings of the IEEE/CVF International Conference on
  Computer Vision}, pages 1453--1463, 2023.

\bibitem{baek2025position}
Eunsu Baek, Keondo Park, Jeonggil Ko, Min-hwan Oh, Taesik Gong, and Hyung-Sin
  Kim.
\newblock Position: {AI} should sense better, not just scale bigger: Adaptive
  sensing as a paradigm shift.
\newblock In {\em The Thirty-Ninth Annual Conference on Neural Information
  Processing Systems Position Paper Track}, 2025.

\bibitem{blundell2015weight}
Charles Blundell, Julien Cornebise, Koray Kavukcuoglu, and Daan Wierstra.
\newblock Weight uncertainty in neural networks.
\newblock In {\em Proceedings of the 32nd International Conference on Machine
  Learning}, ICML, pages 1613--1622, 2015.

\bibitem{corbiere2019addressing}
Charles Corbi{\`e}re, Nicolas Thome, Avner Bar-Hen, Matthieu Cord, and Patrick
  P{\'e}rez.
\newblock Addressing failure prediction by learning model confidence.
\newblock {\em Advances in neural information processing systems}, 32, 2019.

\bibitem{gal2016dropout}
Yarin Gal and Zoubin Ghahramani.
\newblock Dropout as a bayesian approximation: Representing model uncertainty
  in deep learning.
\newblock In {\em Proceedings of the 33rd International Conference on Machine
  Learning}, ICML, pages 1050--1059, 2016.

\bibitem{geifman2017selective}
Yonatan Geifman and Ran El-Yaniv.
\newblock \href{https://proceedings.neurips.cc/paper/2017/hash/4a8423d5e91fda00bb7e46540e2b0cf1-Abstract.html}{Selective classification for deep neural networks.}
\newblock In {\em Advances in Neural Information Processing Systems}, volume~30, 2017.

\bibitem{hsu2020godin}
Yen{-}Chang Hsu, Yilin Shen, Hongxia Jin, and Zsolt Kira.
\newblock Generalized {ODIN:} detecting out-of-distribution image without
  learning from out-of-distribution data.
\newblock In {\em 2020 {IEEE/CVF} Conference on Computer Vision and Pattern
  Recognition, {CVPR} 2020}, pages 10948--10957. Computer Vision Foundation /
  {IEEE}, 2020.

\bibitem{lakshminarayanan2017simple}
Balaji Lakshminarayanan, Alexander Pritzel, and Charles Blundell.
\newblock Simple and scalable predictive uncertainty estimation using deep
  ensembles.
\newblock In {\em Advances in Neural Information Processing Systems},
  volume~30, 2017.

\bibitem{malinin2018prior}
Andrey Malinin and Mark Gales.
\newblock Predictive uncertainty estimation via prior networks.
\newblock In {\em Advances in Neural Information Processing Systems},
  volume~31, 2018.

\bibitem{nado2021uncertainty}
\riskedit{Zachary Nado, Neil Band, Mark Collier, Josip Djolonga, Michael~W. Dusenberry,
  Sebastian Farquhar, Qixuan Feng, Angelos Filos, Marton Havasi, Rodolphe
  Jenatton, Ghassen Jerfel, Jeremiah Liu, Zelda Mariet, Jeremy Nixon, Shreyas
  Padhy, Jie Ren, Tim~G.~J. Rudner, Faris Sbahi, Yeming Wen, Florian Wenzel, Kevin Murphy,
  D. Sculley, Balaji Lakshminarayanan, Jasper Snoek, Yarin Gal, and Dustin Tran.}
\newblock \riskedit{Uncertainty Baselines: Benchmarks for Uncertainty \& Robustness in Deep Learning.}
\newblock \riskedit{\href{https://arxiv.org/abs/2106.04015v3}{arXiv:2106.04015v3}, 2022. Earlier version: Bayesian Deep Learning Workshop at NeurIPS, 2021.}

\bibitem{sensoy2018evidential}
Murat Sensoy, Lance Kaplan, and Melih Kandemir.
\newblock Evidential deep learning to quantify classification uncertainty.
\newblock In {\em Advances in Neural Information Processing Systems},
  volume~31, 2018.

\bibitem{wong2024madeye}
Mike Wong, Murali Ramanujam, Guha Balakrishnan, and Ravi Netravali.
\newblock MadEye: Boosting live video analytics accuracy with adaptive
  camera configurations.
\newblock In {\em 21st USENIX Symposium on Networked Systems Design and
  Implementation (NSDI 24)}, pages 549--568, 2024.

\bibitem{yang2022openood}
Jingkang Yang, Pengyun Wang, Dejian Zou, Zitang Zhou, Kunyuan Ding, Wenxuan
  Peng, Haoqi Wang, Guangyao Chen, Bo~Li, Yiyou Sun, et~al.
\newblock OpenOOD: Benchmarking generalized out-of-distribution detection.
\newblock {\em Advances in Neural Information Processing Systems},
  35:32598--32611, 2022.

\bibitem{luo2016understanding}
Wenjie Luo, Yujia Li, Raquel Urtasun, and Richard Zemel.
\newblock Understanding the effective receptive field in deep convolutional
  neural networks.
\newblock {\em Advances in neural information processing systems}, 29, 2016.

\bibitem{zeiler2014visualizing}
Matthew~D. Zeiler and Rob Fergus.
\newblock Visualizing and understanding convolutional networks.
\newblock In {\em Computer Vision -- ECCV 2014}, pages 818--833. Springer, 2014.

}{}{\errmessage{Cannot append prior references}}

\end{document}